\documentclass[letterpaper]{article} 
\usepackage{aaai2027}  
\usepackage[hyphens]{url}  
\usepackage{graphicx} 
\usepackage{natbib}  
\usepackage{caption} 
\usepackage{subcaption}
\usepackage{docmute}
\usepackage{algorithm}
\usepackage{algorithmic}

\usepackage{newfloat}
\usepackage{listings}
\DeclareCaptionStyle{ruled}{labelfont=normalfont,labelsep=colon,strut=off} 
\floatstyle{ruled}
\newfloat{listing}{tb}{lst}{}
\floatname{listing}{Listing}

\usepackage{booktabs}
\usepackage{multirow}

\usepackage{amsmath}
\usepackage{amssymb}

\title{ProSGS: Spatiotemporal Turbulence Generation via \\Probabilistic Subgrid-Scale Closure}
\author{
    Can Yang,
    Xin Zhang,
    Zhenzhong Wang,
    Donglin Cao,
    Dazhen Lin\thanks{Corresponding author.},
    Min Jiang
}
\affiliations{
    School of Informatics, Xiamen University\\
    dzlin@xmu.edu.cn
}

\begin{document}

\maketitle

\begin{abstract}
Existing diffusion-based approaches for physical modeling often produce overly smooth turbulent flow fields with degraded fine-scale structures.
A resolved turbulent flow can admit many plausible fine-scale realizations, making their generation particularly challenging.
To address this, we propose ProSGS, a physics-guided diffusion framework that reformulates subgrid-scale (SGS) closure as a physics-aligned generative process.
ProSGS uses hierarchical large eddy simulation (LES) filtering as the primary forward degradation, defining resolved-flow targets at successive scales.
The reverse process progressively reconstructs unresolved SGS structures from coarse representations, enabling high-fidelity spatiotemporal flow generation.
The filtered targets support physics-informed regularization at each scale during training, helping preserve spectral, vortical, and dissipative structures.
Across realistic flow benchmarks, ProSGS ranks among the leading methods on most pointwise and physical-fidelity metrics. It also achieves the lowest Jensen--Shannon distance to the observed flow distributions on most statistical comparisons.
\end{abstract}


\section{Introduction}

Recent advances in machine learning have enabled accurate and efficient surrogate modeling for fluid dynamics~\cite{duraisamy2019turbulence,beck2021perspective,taira2025machine,wang2025crossfieldinterfaceawareneuraloperators,wang2026donthandcraftlearngeneralizable}.
Existing surrogate models, including Physics-Informed Neural Networks (PINNs)~\cite{raissi2019physics,11353124}, neural operators~\cite{li2020fourier,tran2023factorizedfourierneuraloperators,hao2024dpotautoregressivedenoisingoperator,liu2026operatorlearningspatialtemporaldisentanglement,liu2026adaptiveoperatorlearningmultiphysics}, Transformer-based architectures~\cite{wu2024transolverfasttransformersolver,hao2023gnot,wang2026endowingmolecularlanguagegeometry}, and emerging physics foundation models, are predominantly deterministic~\cite{mccabe2024multiple,zhang2025omnifluids,wang2026learningphysicallymeaningfulactionable}.
However, within fluid dynamics, turbulent flows are inherently stochastic due to unresolved dynamics, chaotic nonlinear interactions, and environmental variability, making purely deterministic predictions insufficient~\cite{lorenz1969predictability,zaki2025turbulence}.

Generative models, particularly diffusion models, have recently emerged as a promising framework for probabilistic physical modeling~\cite{du2024conditional, zhou2025text2pdelatentdiffusionmodels, hu2025wavelet,wang2026fundiff,yang2026survey,11200037}.
Rather than learning a deterministic mapping, generative models learn a distribution over the solution space, enabling the generation of multiple physically plausible flow solutions.
Diffusion models can still produce overly smooth flow fields with degraded physical fidelity~\cite{rozet2025lostlatentspaceempirical,wang2026fundiff}.
This limitation motivates a generative process that explicitly organizes fine-scale reconstruction by physical scale.

\begin{figure}[t]
    \centering
    \includegraphics[width=0.9\columnwidth]{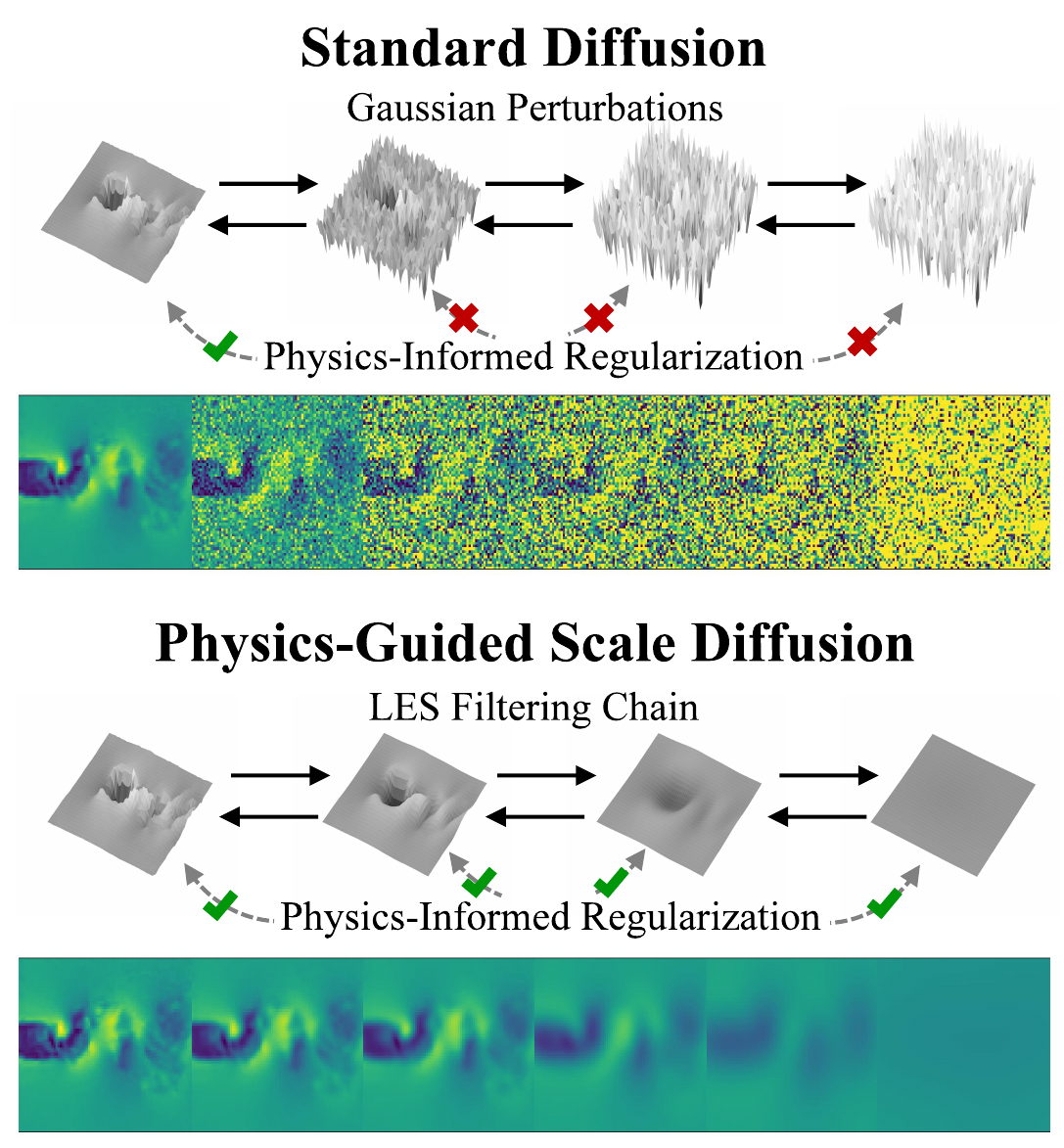}
    \caption{Unlike standard diffusion with Gaussian noise, our method introduces a forward LES filtering chain with physically meaningful intermediate states and a reverse process for progressive finer-scale flow generation.}
    \label{fig:brief}
\end{figure}

Geometry constrains many natural-image textures, whose variations are often correlated and repetitive~\cite{barron2014shape,portilla2000parametric}. Averaging plausible realizations of such textures can retain visual sharpness.
Conditioning on the same large-scale turbulent flow can still admit numerous plausible small-scale realizations with different phases, spatial locations, and morphologies~\cite{farge2001coherent,zaki2025turbulence}.
A pointwise conditional mean averages over these alternatives, causing phase cancellation, spatial smearing, and morphological averaging that suppress coherent structures~\cite{1456290,bishop1995neural}.
Such averaging can reduce pointwise errors and wash out intermittent structures that contribute to energy transfer and dissipation.
The challenge for a generative model is to sample physically consistent fine-scale structures from these alternatives.

Existing diffusion-based approaches typically rely on predefined corruption processes, such as Gaussian perturbations \cite{rombach2022high, ho2022video} or generic degradation operators~\cite{daras2022softdiffusionscorematching,bansal2023cold,rissanen2023generativemodellinginverseheat}.
These formulations have proven effective for images. In turbulent flows, the forward process can also reflect the separation between resolved and unresolved motions.
Resolving all turbulent scales is prohibitively costly. In large eddy simulation (LES), filtering separates resolved motions from unresolved SGS fluctuations at a prescribed scale~\cite{sagaut2006large}. Successively wider filters remove progressively more structure. The discarded motions still contribute to energy transfer and dissipation, motivating SGS closure~\cite{stolz1999approximate}.
This hierarchy gives the generative process a resolved-flow interpretation at each filter width.
ProSGS formulates the reverse process as probabilistic inverse filtering and learns to restore the SGS increment discarded between adjacent LES resolutions.
The filtered flow at each level provides a target for physics-informed supervision of the corresponding reconstruction.
This supervision discourages over-smoothing and encourages the generated fine scales to retain turbulent spectra and coherent structures.

Motivated by this perspective, we propose ProSGS, a physics-guided diffusion framework that reformulates probabilistic subgrid-scale (SGS) closure as a physics-aligned generative process over a hierarchy of filtered flow representations. Our main contributions are summarized as follows:

\begin{itemize}
  \item We reformulate probabilistic SGS closure as a physics-guided diffusion process with hierarchical LES filtering and probabilistic inverse filtering, yielding physically meaningful intermediate states.
  \item The physically meaningful intermediate states enable physics supervision throughout the reverse process, mitigating over-smoothing while preserving turbulent spectra and coherent flow structures.
  \item Experiments on four realistic flow benchmarks evaluate pointwise accuracy, physical fidelity, and statistical consistency against deterministic and generative baselines, with particularly strong results on Cylinder and Combustion.
\end{itemize}

\section{Related Work}
\paragraph{Physics-Guided Diffusion Models.}
Physics-guided diffusion models can be broadly categorized into three classes:
soft-constrained methods, which enforce governing equations through physics-informed losses~\cite{bastek2025physicsinformeddiffusionmodels,zhang2025physics};
hard-constrained methods, which embed physical priors into network architectures \cite{hu2025wavelet,wang2026fundiff};
and conditional generative models~\cite{zhou2025text2pdelatentdiffusionmodels,cao2025latentknowledgeguidedvideodiffusion}, which incorporate physical priors, such as governing equations, boundary conditions, or optical flow, as conditioning embeddings.
Despite these differences, existing methods generally adopt predefined forward corruption processes inherited from image generation, most commonly Gaussian perturbations.
Generative Modelling with Inverse Heat Dissipation and Blurring Diffusion Models use heat-kernel Gaussian smoothing to generate images~\cite{rissanen2023generativemodellinginverseheat,hoogeboom2023blurring}.
Other structured degradation processes include the dynamics-informed interpolation of DYffusion~\cite{cachay2023dyffusiondynamicsinformeddiffusionmodel}.
ProSGS uses the shared Gaussian scale space to define LES-resolved targets and supervise the missing fine-scale increments at successive resolutions.

\paragraph{Data-driven SGS Closure.}
Classical SGS closure models estimate unresolved turbulence through phenomenological constitutive relations \cite{nicoud1999subgrid,stolz2001approximate}.
Although computationally efficient, their empirical assumptions often limit generalization across flow regimes.
With the increasing availability of high-fidelity flow field data, learning-based SGS modeling has emerged, spanning CNNs~\cite{guan2023learning}, graph neural networks~\cite{KIM2026107200}, neural operators~\cite{zhao2025lesnets}, and Transformers~\cite{li2024transformer}.
More recently, generative models have been introduced to capture the stochastic nature of unresolved turbulence by learning conditional distributions rather than deterministic mappings~\cite{maejima2025unsupervised,cheng2025generative,DONG2025114005}.
Despite these advances, existing methods largely formulate SGS closure as a supervised prediction problem conditioned on filtered flow fields, while rarely exploiting the hierarchical filtering operation intrinsic to LES as a guiding principle for model design.

\begin{figure*}[t]
    \centering
    \includegraphics[width=0.95\textwidth]{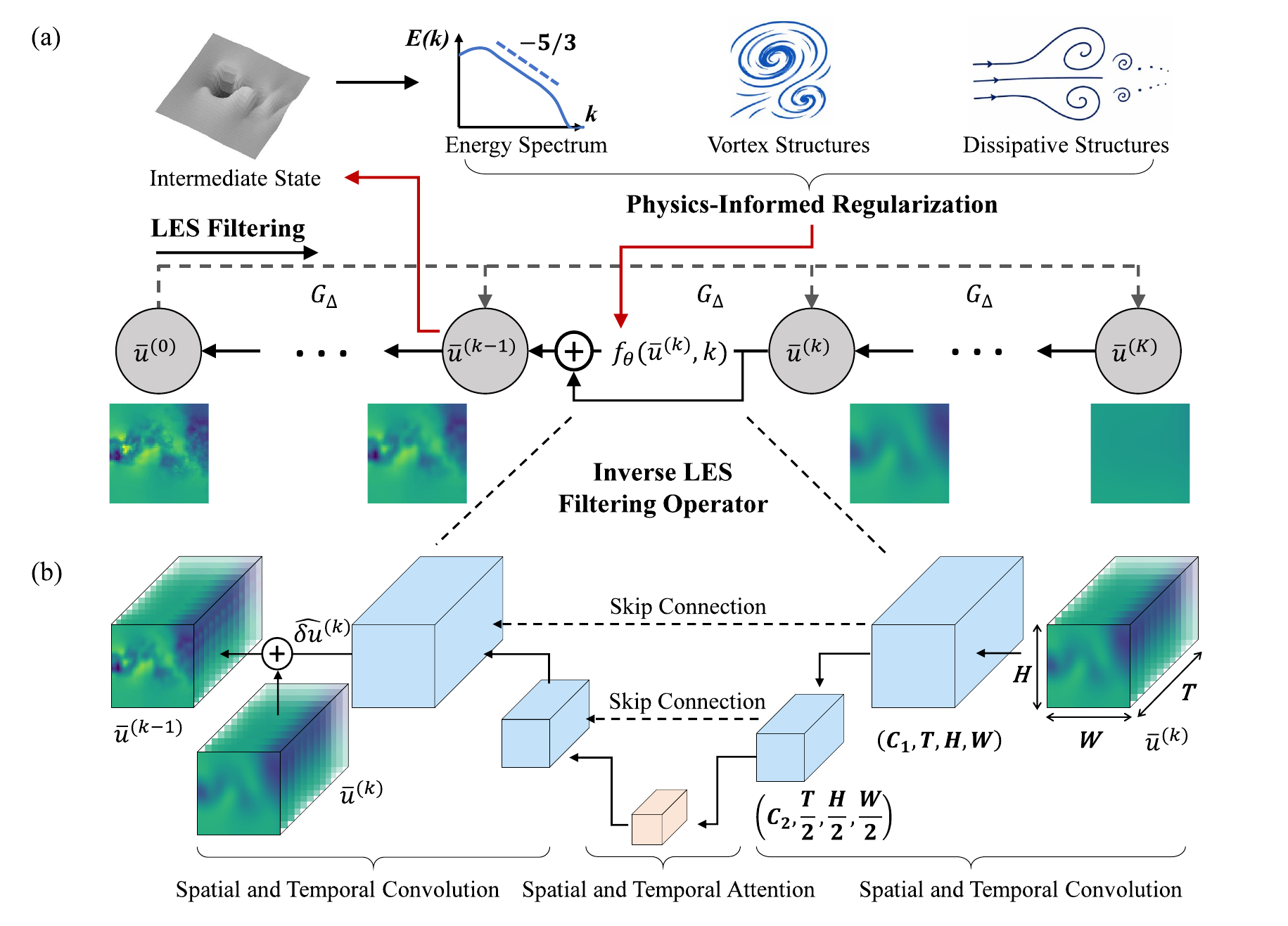}
    \caption{The overall framework of ProSGS.
(a) Physics-guided diffusion process with hierarchical LES filtering and probabilistic inverse filtering. Physically meaningful intermediate states enable physics-informed regularization throughout the reverse process. (b) The spatiotemporal network architecture for turbulent flow modeling utilizing the spatiotemporal inflation.
    }
    \label{fig:architecture}
\end{figure*}

\section{Methodology}

\subsection{Problem Setup}

We consider a PDE-governed field $u(\mathbf{x}, s) \in \mathbb{R}^{d_u}$ on $\Omega \subset \mathbb{R}^d$ ($d \in \{2,3\}$), where $s$ is physical time.
Large Eddy Simulation (LES) applies a spatial low-pass filter $G_{\Delta}$ to separate the resolved large-scale motions from the unresolved SGS fluctuations:
\begin{equation}
\bar{u}(\mathbf{x}, s) = (G_{\Delta} * u)(\mathbf{x}, s), \quad u' \triangleq u - \bar{u},
\end{equation}
where $\Delta$ is the filter width.
SGS closure aims to recover the influence of the discarded unresolved dynamics $u'$ from the resolved field $\bar{u}$.
In our benchmarks, the task is to generate a full trajectory conditioned on its observed first frame, starting from a coarse trajectory sampled from filtered training data.

\paragraph{LES Filtering Chain.}
Rather than viewing SGS closure as a single-scale reconstruction problem, we construct a progressive filtering chain:
\begin{equation}
u \equiv \bar{u}^{(0)} \xrightarrow{G_{\Delta}} \bar{u}^{(1)} \xrightarrow{G_{\Delta}} \dots \xrightarrow{G_{\Delta}} \bar{u}^{(K)},
\label{eq:filteringchain}
\end{equation}
where the effective filter width grows monotonically as the filter is repeatedly applied.
Repeated filtering progressively attenuates small-scale fluctuations, yielding smoother flow fields.

\paragraph{Probabilistic SGS Closure.}
We formulate probabilistic SGS closure as sampling unresolved structures conditional on the resolved flow, according to the inverse filtering distribution
\begin{equation}
p\!\left(\bar{u}^{(0)}\,\middle|\,\bar{u}^{(K)}\right).
\label{eq:inversefiltering}
\end{equation}
Rather than reconstructing all missing scales in a single step, we decompose the inverse filtering process into a sequence of adjacent-scale reconstruction tasks:
\begin{equation}
\delta u^{(k)} \triangleq \bar{u}^{(k-1)} - \bar{u}^{(k)}, \quad k = 1, \dots, K,
\label{eq:increment}
\end{equation}
yielding progressive reconstruction:
\begin{equation}
\bar{u}^{(0)} = \bar{u}^{(K)} + \sum_{k=1}^{K} \delta u^{(k)}.
\label{eq:factorization}
\end{equation}
Each increment $\delta u^{(k)}$ represents the SGS information discarded between two neighboring filtering levels.
This factorization decomposes the highly multimodal inverse problem into a sequence of physically meaningful local inverse filtering tasks.
For velocity fields, we can estimate the structural SGS stress at a chosen scale by evaluating $\tau_{ij}=\overline{u_i u_j}-\bar u_i\bar u_j$ on the reconstructed fine field~\cite{stolz1999approximate}.
Our a priori evaluation assesses the generated fields and their statistics.

\subsection{Physics-Guided Diffusion Process}

\begin{figure}[t]
    \centering
    \includegraphics[width=0.95\columnwidth]{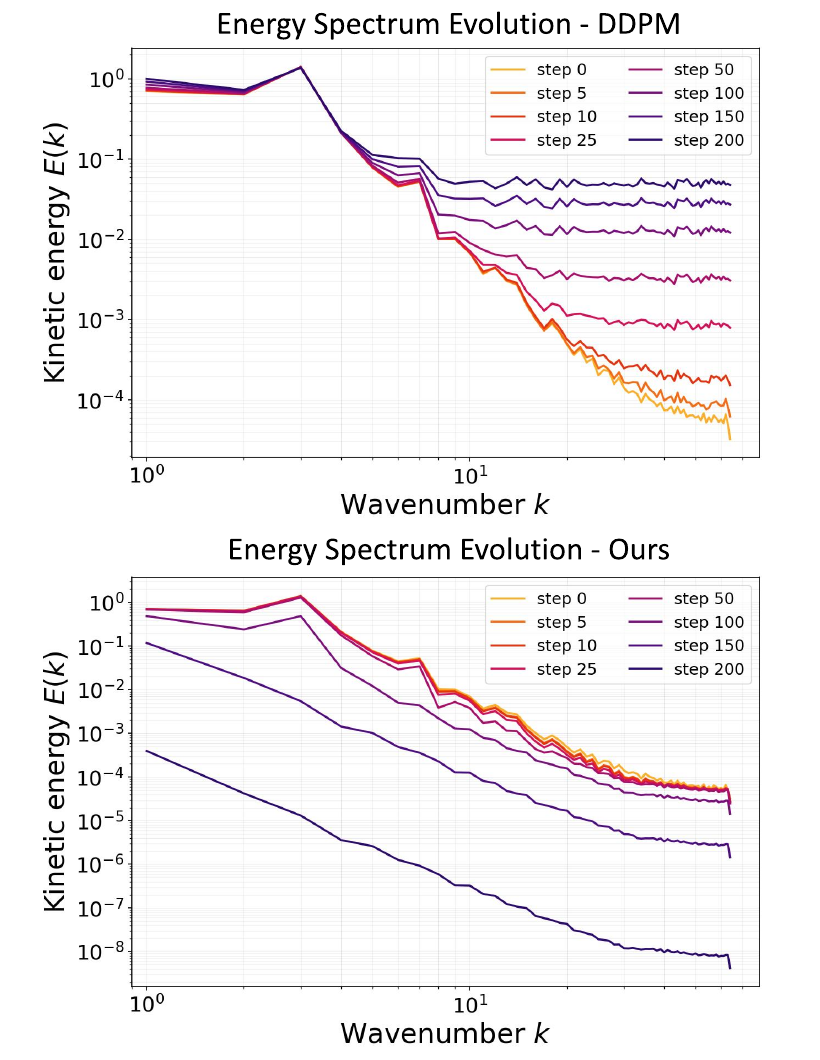}
    \caption{Kinetic energy spectra along the DDPM and ProSGS forward processes. ProSGS filtering preferentially attenuates high wavenumbers.}
    \label{fig:comparison_spectrum}
\end{figure}

We realize the LES filtering hierarchy in Equation~\eqref{eq:filteringchain} as a continuous Gaussian scale space,
\begin{equation}
\bar{u}^{(t)}
=
G_t*\bar{u}^{(0)},
\label{eq:continuous_filter}
\end{equation}
where $\bar{u}^{(0)}$ denotes the original field, $t\ge0$ is the continuous filtering scale, and $G_t$ is the Gaussian kernel
\begin{equation}
G_t(\mathbf{x})
=
\frac{1}{(4\pi t)^{d/2}}
\exp
\left(
-\frac{\|\mathbf{x}\|^2}{4t}
\right).
\end{equation}
Under the convolution assumptions in Appendix~A.1, normalized Gaussian filtering preserves the spatial mean and commutes with divergence. In particular, filtered divergence-free velocity fields remain incompressible.
As the filtering scale increases, high wavenumbers are preferentially attenuated in the kinetic energy spectrum (Figure~\ref{fig:comparison_spectrum}).
The resulting clean targets retain the resolved large-scale flow as small-scale fluctuations are progressively removed. Appendix~A.1 derives these properties and compares the spectral effects of filtering and Gaussian noise.
Importantly, the family of Gaussian filters satisfies the semigroup property
\begin{equation}
G_{t_1+t_2}
=
G_{t_1}*G_{t_2},
\qquad
t_1,t_2\ge0,
\label{eq:semigroup}
\end{equation}
which implies
\begin{equation}
\bar{u}^{(t_2)}
=
G_{t_2-t_1}*\bar{u}^{(t_1)},
\qquad
t_2>t_1.
\end{equation}
The semigroup property lets us sample the LES chain from this continuous scale space. Each level is obtained directly from the original field, enabling efficient sampling of arbitrary training levels.
Finally, the continuous filtering trajectory is discretized into $K$ filtering levels using logarithmically spaced filtering scales
\begin{equation}
\begin{aligned}
t_k
=
\exp
&\left(
\ln t_{\min}
+
\frac{k}{K}
\left(
\ln t_{\max}
-
\ln t_{\min}
\right)
\right),
\\
k&=1,\ldots,K,
\end{aligned}
\end{equation}
with $t_0=0$ corresponding to the original flow field.
The resulting forward degradation is defined as
\begin{equation}
\bar{u}^{(k)}
=
G_{t_k}*\bar{u}^{(0)}
+
\sigma_{\mathrm{noise}}\boldsymbol{\epsilon},
\qquad
\boldsymbol{\epsilon}
\sim
\mathcal{N}(\mathbf0,\mathbf I),
\label{eq:forward}
\end{equation}
This defines a Gaussian marginal $q(\bar{u}^{(k)}\mid\bar{u}^{(0)})$ with mean $G_{t_k}*\bar{u}^{(0)}$ and covariance $\sigma_{\mathrm{noise}}^2\mathbf I$.
The perturbation keeps the marginal nondegenerate. Its variance is $0.25\%$ of the standardized signal variance in our experiments, and individual perturbations can alter the spatial mean and divergence (Appendix~A.4).

\subsection{Physics-Guided Reverse Reconstruction}

At reverse level $k$, the network predicts the discarded SGS increment from the filtered field $\bar{u}^{(k)}$,
\begin{equation}
\hat{\delta u}^{(k)}
=
f_\theta(\bar{u}^{(k)},k),
\qquad
\bar{u}_{\rm pred}
=
\bar{u}^{(k)}
+
\hat{\delta u}^{(k)},
\label{eq:reverse}
\end{equation}
where $f_\theta$ is the shared inverse filter conditioned on $k$, and $\bar{u}_{\rm pred}$ is the mean of the reverse sampling update.
\begin{figure*}[t]
    \centering
    \includegraphics[width=0.95\textwidth]{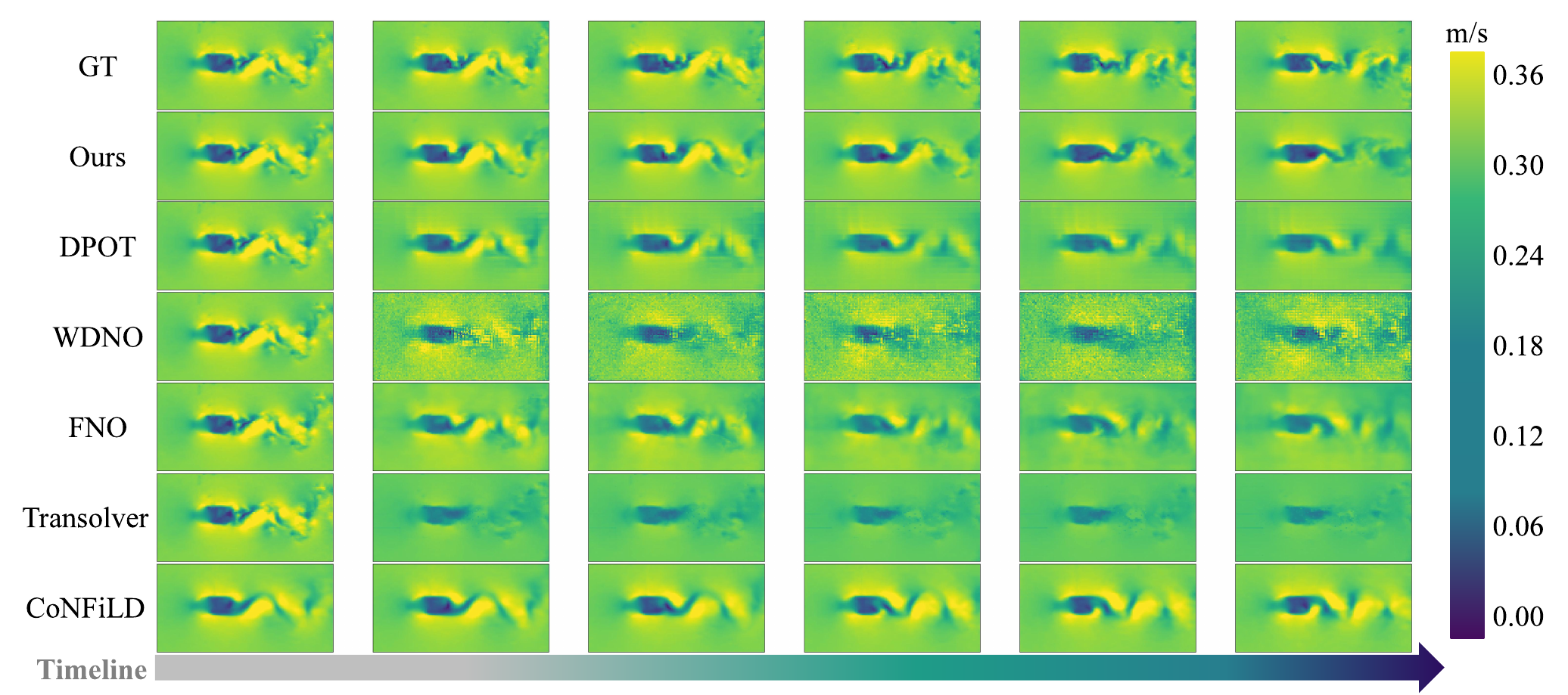}
    \caption{Qualitative comparison of different models for spatiotemporal turbulence modeling on the same ground-truth trajectory.}
    \label{fig:results}
    \label{fig:qualitative}
\end{figure*}
During training, we randomly sample a filtering level $k$, construct the adjacent-scale pair $(\bar{u}^{(k)},\bar{u}^{(k-1)})$ using the forward filtering process in Equation~\eqref{eq:forward}, and optimize the reconstruction objective,
\begin{equation}
\mathcal{L}_{\text{spatial}} = \mathbb{E}_{u_0, k, \boldsymbol{\epsilon}} \Big[ \big\| \bar{u}^{(k-1)} - \big(\bar{u}^{(k)} + f_\theta(\bar{u}^{(k)}, k)\big) \big\|_1 \Big].
\end{equation}

\paragraph{Physics-Informed Regularization}

Gaussian filtering provides targets for supervising the spectral and spatial structure of each intermediate reconstruction.
We regularize complementary properties of turbulence at every training level. The overall training objective is
\begin{equation}
\mathcal L
=
\mathcal L_{\rm spatial}
+
w_{\rm freq}\mathcal L_{\rm freq}
+
w_{\rm grad}\mathcal L_{\rm grad}
+
w_{\rm lap}\mathcal L_{\rm lap},
\end{equation}
where $w_{\rm freq}$, $w_{\rm grad}$, and $w_{\rm lap}$ denote the corresponding loss weights of the regularization terms.

The spectral term matches complex Fourier coefficients, including phase, between the target and reconstructed fields,
\begin{equation}
\mathcal{L}_{\text{freq}} \!=\! \big\| \mathrm{RFFT}(\!\bar{u}^{(k-1)}\!) \!-\! \mathrm{RFFT}(\bar{u}_{\rm pred}) \big\|_1.
\end{equation}
We measure spectral fidelity in evaluation using a shell-averaged energy spectrum (Appendix~C.5).
Beyond spectral fidelity, accurately recovering turbulent flows also requires preserving local deformation and coherent vortical structures. We therefore constrain the first-order spatial derivatives by
\begin{equation}
\mathcal{L}_{\text{grad}} = \sum_{i=1}^d \big\| \nabla_i \bar{u}^{(k-1)} - \nabla_i \bar{u}_{\text{pred}} \big\|_1.
\end{equation}
Finally, to better recover thin shear layers and dissipative structures dominated by higher-order spatial variations, we further regularize the second-order derivatives through
\begin{equation}
\mathcal{L}_{\text{lap}} = \big\| \mathbf{K}_{\text{Lap}} * \bar{u}^{(k-1)} - \mathbf{K}_{\text{Lap}} * \bar{u}_{\text{pred}} \big\|_1,
\end{equation}
where $\mathbf K_{\rm Lap}$ denotes the discrete Laplacian kernel.
We optimize these terms jointly with the reconstruction loss against the finer-scale target at each sampled level. The losses encourage spectral agreement, local deformation and vorticity, and features associated with dissipation (Appendix~A.3).

\paragraph{Reverse Sampling}
During inference, reconstruction starts from $\bar u^{(K)}$, sampled from coarsely filtered training clips. Sampling favors clips with first-frame spatial means close to that of the observed first frame (Appendix~A.5).
This frame is the only test observation and is progressively injected into the current field passed to $f_\theta$ (Appendix~C.7).
The base reverse update reconstructs finer filtering levels as
\begin{equation}
\bar u^{(k-1)}
\!=\!
\bar u^{(k)}
\!+\!
f_\theta(\bar u^{(k)},k)
\!+\!
\sigma_{\mathrm{sample}}\boldsymbol{\epsilon},
\,\,\,
\boldsymbol\epsilon
\sim
\mathcal N(\mathbf0,\mathbf I),
\end{equation}
for $k=K,\ldots,1$. The Gaussian transition has the mean from Equation~\eqref{eq:reverse} and covariance $\sigma_{\mathrm{sample}}^2\mathbf I$.
The adjacent-scale reconstruction loss fits the mean. Composing the reverse transitions defines the inverse distribution in Equation~\eqref{eq:inversefiltering}. Samples vary through both the prior draw and the reverse noise, whose scale matches the training noise (Appendix~A.5).

\begin{table*}[t]
\centering
\begin{tabular}{llccccc}
\toprule
\textbf{Benchmark} & \textbf{Method} & \textbf{MAE $\downarrow$} & \textbf{RMSE $\downarrow$} & \textbf{Rel. $L_2$ $\downarrow$} & \textbf{Energy Spec. $\downarrow$} & \textbf{Vorticity $\downarrow$} \\
\midrule
\multirow{6}{*}{Cylinder}
& FNO          & 0.0462 & 0.0674 & 0.3503 & 0.0411 & 0.7997 \\
& Transolver   & 0.0536 & 0.0751 & 0.3874 & 0.0514 & 0.9137 \\
& DPOT         & \underline{0.0426} & \underline{0.0640} & \textbf{0.1711} & 0.0228 & \textbf{0.6025} \\
& WDNO         & 0.0552 & 0.0793 & 0.3677 & 0.0331 & 1.4482 \\
& CoNFiLD      & 0.0454 & 0.0669 & 0.3422 & \underline{0.0152} & 0.8153 \\
& \textbf{ProSGS} & \textbf{0.0198} & \textbf{0.0428} & \underline{0.2647} & \textbf{0.0135} & \underline{0.7089} \\
\midrule
\multirow{6}{*}{Foil}
& FNO          & 0.0108 & 0.0173 & \underline{0.0511} & 0.0004 & \underline{0.7945} \\
& Transolver   & 0.0182 & 0.0281 & 0.0775 & 0.0015 & 0.8282 \\
& DPOT         & \underline{0.0081} & \textbf{0.0108} & 0.0513 & 0.0010 & 6.0906 \\
& WDNO         & 0.0145 & 0.0188 & 0.0898 & \underline{0.0003} & 3.4778 \\
& CoNFiLD      & 0.0084 & 0.0169 & 0.1312 & \textbf{0.0001} & 0.9892 \\
& \textbf{ProSGS} & \textbf{0.0066} & \underline{0.0156} & \textbf{0.0371} & 0.0008 & \textbf{0.7717} \\
\midrule
\multirow{6}{*}{Combustion}
& FNO          & 0.0232 & 0.0432 & 2.7312 & \underline{0.1681} & -- \\
& Transolver   & 0.0521 & 0.0822 & 2.9580 & 0.2925 & -- \\
& DPOT         & \underline{0.0167} & \underline{0.0404} & \underline{1.2784} & 0.5306 & -- \\
& WDNO         & 0.0349 &  0.0531 & 2.3657 & 1.2071 & -- \\
& CoNFiLD      & 0.0398 & 0.0456 & 2.1592 & 0.2524 & -- \\
& \textbf{ProSGS} & \textbf{0.0059} & \textbf{0.0232} & \textbf{0.6770} & \textbf{0.0665} & -- \\
\midrule
\multirow{6}{*}{PoolFire}
& FNO          & 0.1917 & 0.3723 & 0.9108 & \underline{0.1043} & 0.9993 \\
& Transolver   & 0.1674 & 0.2985 & 0.9956 & 0.3342 & 0.2815 \\
& DPOT         & \textbf{0.0900} & 0.1953 & 0.4771 & \textbf{0.0371} & 0.7132 \\
& WDNO         & 0.1496 & 0.2112 & 0.3743 & 0.3035 & 0.7546 \\
& CoNFiLD      & 0.1378 & \underline{0.1926} & \underline{0.1415} & 0.1873 & \underline{0.2412} \\
& \textbf{ProSGS} & \underline{0.0953} & \textbf{0.1724} & \textbf{0.1237} & 0.1894 & \textbf{0.1628} \\
\bottomrule
\end{tabular}
\caption{Quantitative comparison of ProSGS with representative methods across four benchmarks. Lower values indicate better performance. The best and second-best results are highlighted in \textbf{bold} and \underline{underlined}, respectively. Combustion is a single-channel OH chemiluminescence intensity field, for which the vorticity error is not applicable ($-$).}
\label{tab:quantitative}
\end{table*}

\subsection{Spatiotemporal Inflation}

The proposed framework is agnostic to network architecture.
In this work, we instantiate the reverse network with the Karras U-Net~\cite{karras2024analyzingimprovingtrainingdynamics} as the spatial backbone and extend it to a spatiotemporal model using the two-stage inflation strategy proposed in Lumiere~\cite{10.1145/3680528.3687614}.
Direct training on spatiotemporal flow fields of shape $(B,C,T,L_1,\ldots,L_d)$ with full spatiotemporal convolutions incurs substantial computational and memory costs.
Instead, we first pretrain the spatial backbone on individual flow snapshots to learn SGS reconstruction across different filtering levels, and then inflate it into the temporal domain by inserting temporal modules while preserving the pretrained spatial parameters.
Both stages share the same physics-informed regularization.
The detailed architecture is provided in Appendix~B.

\begin{table*}[t]
\centering
\begin{tabular}{llccccc}
\toprule
\textbf{Benchmark} & \textbf{Variant} & \textbf{MAE $\downarrow$} & \textbf{RMSE $\downarrow$} & \textbf{Rel. $L_2$ $\downarrow$} & \textbf{Energy Spec. $\downarrow$} & \textbf{Vorticity $\downarrow$} \\
\midrule
\multirow{4}{*}{Cylinder}
& Gaussian Diffusion          & 0.0589 & 0.0724 & 0.3784 & 0.0865 & 1.1592 \\
& w/o Physics Informed Loss   & 0.0226 & 0.0763 & \textbf{0.2587} & 0.1358 & 0.8184 \\
& w/o LES Filtering           & 0.0283 & 0.0456 & 0.2634 & 0.1526 & 1.2287 \\
& \textbf{Full Model}         & \textbf{0.0198} & \textbf{0.0428} & 0.2647 & \textbf{0.0135} & \textbf{0.7089} \\
\midrule
\multirow{4}{*}{Combustion}
& Gaussian Diffusion          & 0.0265 & 0.0347 & \textbf{0.5168} & 1.2783 & -- \\
& w/o Physics Informed Loss   & 0.0087 & 0.0723 & 1.1264 & 0.2056 & -- \\
& w/o LES Filtering           & 0.0163 & 0.0892 & 2.1375 & 0.2347 & -- \\
& \textbf{Full Model}         & \textbf{0.0059} & \textbf{0.0232} & 0.6770 & \textbf{0.0665} & -- \\
\bottomrule
\end{tabular}
\caption{Component ablation study on RealPDEBench-Cylinder and RealPDEBench-Combustion.}
\label{tab:ablation}
\end{table*}

\section{Experiments}

\subsection{Experimental Setup}

\paragraph{Datasets and Baselines.}
We evaluate ProSGS on four realistic benchmarks covering diverse turbulent flow regimes.
Three benchmarks are from RealPDEBench—Cylinder, Foil, and Combustion—which provides both numerically simulated and experimentally measured flow fields \cite{hu2026realpdebenchbenchmarkcomplexphysical}.
In our experiments, we use only the experimentally measured data for training and evaluation.
The fourth benchmark is from REALM—PoolFire—which is a numerically simulated 3D dataset \cite{mao2026benchmarkingneuralsurrogatesrealistic}.
All datasets follow their original training, validation, and test splits.
We compare ProSGS with representative spatiotemporal diffusion models, CoNFiLD~\cite{du2024conditional} and WDNO~\cite{hu2025wavelet}, and deterministic surrogates, FNO~\cite{li2020fourier}, Transolver~\cite{wu2024transolverfasttransformersolver}, and DPOT~\cite{hao2024dpotautoregressivedenoisingoperator}.
PDE-Refiner~\cite{lippe2023pderefiner} also targets high-frequency recovery through iterative denoising of one-step forecasts in long rollouts. Our benchmark comparison focuses on representative neural operators and spatiotemporal diffusion generators.

\paragraph{Inference Protocol.}
Evaluation windows contain 64 frames for Cylinder and 32 for the other datasets.
ProSGS and CoNFiLD condition on the first ground-truth frame, with diffusion posterior sampling for CoNFiLD.
FNO, Transolver, DPOT, and WDNO use 20 ground-truth context frames and predict in 20-frame autoregressive blocks. The last context frame is the first frame of the evaluation window.
ProSGS generates 2D trajectories jointly and PoolFire trajectories in eight-frame autoregressive blocks.

\paragraph{Evaluation Metrics.}
We evaluate ProSGS from three perspectives:
(1)~Prediction Accuracy---RMSE, MAE, and Relative $L_2$ Error;
(2)~Physical Fidelity---Energy Spectrum Error and Vorticity Error;
(3)~Statistical Consistency---probability density functions (PDFs) of field quantities, including velocity components and vorticity magnitude, and their Jensen--Shannon distance (JSD) from ground truth. JSD is the square root of the divergence (Appendix~C.5).
Pointwise scores use one trajectory per test case. Statistical comparisons pool ten realizations per case for generative models.

\paragraph{Implementation Details.}
ProSGS is optimized using Adam with an initial learning rate of $1\times10^{-2}$ and cosine annealing. Batch sizes are 16 for spatial pretraining and 4 for spatiotemporal fine-tuning, with each stage trained for 30K iterations. The loss weights are set to
$w_{\mathrm{freq}}=0.1$,
$w_{\mathrm{grad}}=0.5$,
and
$w_{\mathrm{lap}}=0.05$.
The 2D ProSGS model has approximately 330M parameters. On Cylinder, 299M spatial parameters are frozen during temporal fine-tuning and 30.8M temporal parameters are trainable. The DPOT-L baseline has approximately 0.5B parameters.
We use $K=200$ and $\sigma_{\mathrm{noise}}=\sigma_{\mathrm{sample}}=0.05$. All experiments use a single NVIDIA A40 GPU.
Baselines follow their official implementations. FNO, Transolver, DPOT, and WDNO use official checkpoints on the 2D benchmarks and are retrained on PoolFire. CoNFiLD is retrained on all four (Appendix~C.4).

Full dataset specifications, implementation details, hyperparameter analyses, baseline configurations, and metric definitions are provided in Appendix C.

\begin{figure}[t]
\centering
\includegraphics[width=0.95\columnwidth]{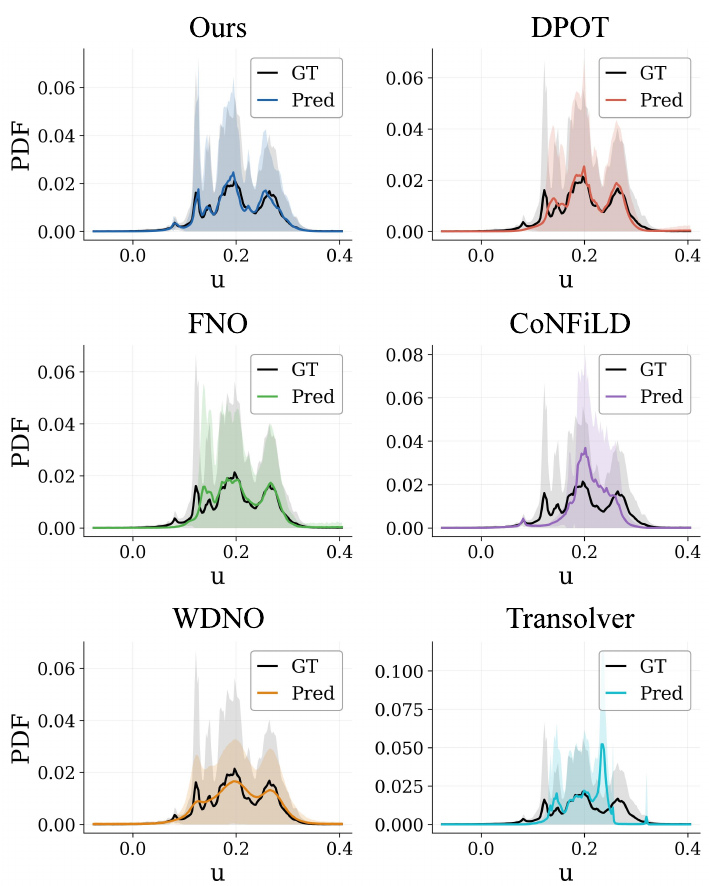}
\caption{Cylinder PDFs for velocity component $u$. Lines show mean PDFs and bands show variation across test samples. Generative models pool ten realizations per case.}
\label{fig:pdf_comparison}
\end{figure}

\begin{table}[t]
\centering
\begin{tabular*}{\columnwidth}{@{\extracolsep{\fill}}lccc}
\toprule
\textbf{Method} & \textbf{JSD}$_u$ $\downarrow$ & \textbf{JSD}$_v$ $\downarrow$ & \textbf{JSD}$_{\text{vort}}$ $\downarrow$ \\
\midrule
FNO          & 0.2518 & 0.1225 & 0.1121 \\
Transolver   & 0.7280 & 0.5942 & 0.4123 \\
DPOT         & 0.2287 & 0.1357 & 0.1238 \\
WDNO         & 0.3247 & 0.3122 & 0.4833 \\
CoNFiLD      & 0.5525 & 0.1870 & 0.1855 \\
\textbf{ProSGS} & \textbf{0.0875} & \textbf{0.0920} & \textbf{0.1001} \\
\bottomrule
\end{tabular*}
\caption{Jensen--Shannon distance (JSD) to the ground-truth PDFs on RealPDEBench-Cylinder.}
\label{tab:jsd}
\end{table}

\subsection{Benchmarking and Evaluation}

\paragraph{Quantitative Results.}
Table~\ref{tab:quantitative} compares complete systems with different backbones, capacities, and inference protocols.
ProSGS ranks first on 13 and second on four of 19 benchmark--metric pairs, and leads all reported metrics on Combustion.
DPOT has the lowest relative $L_2$ and vorticity errors on Cylinder. On Foil, DPOT leads RMSE and CoNFiLD leads spectrum error. On PoolFire, DPOT leads MAE and spectrum error.
ProSGS ranks fourth on spectrum error on both Foil and PoolFire. These trade-offs motivate examining pointwise, physical, and distributional results together.

\paragraph{Physical and Statistical Analysis.}
Figure~\ref{fig:qualitative} presents qualitative comparisons on Cylinder, demonstrating that ProSGS faithfully generates both large-scale coherent structures and fine-scale vortical structures.
CoNFiLD suffers from over-smoothing. WDNO tends to alleviate this issue by leveraging a wavelet-based inductive bias, but it may introduce spurious high-frequency details. The deterministic baselines exhibit even worse physical fidelity with over-smoothing, artifacts, and spurious structures.
More visualizations are provided in Appendix D.
These results suggest that pointwise metrics alone are insufficient to evaluate physical consistency, as over-smoothing can yield low pointwise errors while failing to capture the underlying turbulent dynamics.
Figure~\ref{fig:pdf_comparison} compares PDFs of the quantity $u$ against the ground truth (GT), where ProSGS closely matches the GT distribution across the full range, including the heavy tails of extreme events. In contrast, deterministic baselines systematically underestimate tail probabilities, while generative baselines either overestimate or underestimate the tails.
Table~\ref{tab:jsd} further confirms this via JSD, where ProSGS attains the lowest JSD across all three quantities.
The supplementary comparisons confirm the lowest JSD on 10 of 11 quantities across the four benchmarks (Appendix~D.2). These pooled statistics characterize ensemble agreement with the observed fields.


\subsection{Ablation Studies}

To assess each component across flow regimes, we compare four variants on Cylinder and Combustion (Table~\ref{tab:ablation}):
(1)~Gaussian Diffusion, with standard Gaussian noise corruption and no physics-informed losses;
(2)~w/o Physics Informed Loss, with LES filtering alone;
(3)~w/o LES Filtering, with Gaussian noise corruption and all physics-informed losses;
(4)~Full Model, the complete ProSGS framework.
Appendix~C details each variant.
With the Karras U-Net backbone fixed, removing either LES filtering or the physics-informed losses increases spectrum error on both benchmarks. The full model's results support complementary benefits from the two components.
Some variants achieve lower relative $L_2$ errors without consistent gains on other metrics, suggesting a trade-off between pointwise accuracy and physical consistency.

\paragraph{Limitations.}
Fixed isotropic filtering can attenuate strongly anisotropic near-wall structures and sharp interfaces early in the hierarchy. Recovering them depends more heavily on the training data's coverage of these structures and flow regimes.


\section{Conclusion}

We propose ProSGS, a physics-guided diffusion framework that reformulates probabilistic SGS closure as multi-scale inverse filtering.
The forward LES filtering chain organizes the generative process by resolved scale. Physics-informed regularization at each level helps preserve spectral and structural detail throughout reconstruction.
Experiments on four benchmarks show competitive flow-field generation and reconstruction, with close agreement in ensemble statistics. The Cylinder and Combustion ablations support complementary contributions from LES filtering and scale-wise regularization.
Future work includes extending the framework to other PDE-governed systems, coupling it to LES solvers, and assessing uncertainty calibration under fixed conditioning.

\section*{Acknowledgments}

This work was supported in part by the National Natural Science Foundation of China under Grant Nos.~52535009,
and by the Open Project Program of the Fujian Key Laboratory of Big Data Application and Intellectualization for Tea Industry, Wuyi University \mbox{(No.~FKLBDAITI202401)}.

\bibliography{aaai2027}


\begingroup
\makeatletter
\setcounter{secnumdepth}{1}
\renewcommand{\@seccntformat}[1]{}
\makeatother
\numberwithin{equation}{section}
\numberwithin{figure}{section}
\numberwithin{table}{section}

\renewcommand{\bibliography}[1]{}

\appendix
\section{Appendix A}


\subsection{A.1 Why Gaussian Filtering Provides a Physics-Aligned Scale-Space Representation}

Figure~3 of the main text illustrates that Gaussian filtering preferentially attenuates high wavenumbers. Additive white noise raises the expected power per mode, with the largest relative effect where the original signal is weak. We derive these spectral effects below.

\paragraph{Choice of Gaussian Filtering for LES.}
In LES, spatial filtering defines the resolved scales. Common choices include the sharp spectral cutoff, the box (top-hat) filter, and the Gaussian filter~\cite{sagaut2006large}. A sharp cutoff can produce ringing near steep gradients, and a box filter provides compact spatial support. We choose the Gaussian kernel for its smooth decay in physical and Fourier space and its continuous semigroup property ($G_{t_1+t_2} = G_{t_1} * G_{t_2}$). The semigroup gives direct access to any level of the filtering hierarchy during training. The kernel also solves the forward heat equation ($\partial_t u = \Delta u$), providing a well-defined smoothing trajectory indexed by the filtering scale $t$.

\paragraph{Kinetic Energy Spectrum.}
For a turbulent flow field $u(\mathbf{x})$, the kinetic energy spectrum $E(k)$ follows a characteristic power-law decay $E(k) \propto k^{-\alpha}$ in the inertial subrange~\cite{sagaut2006large}.

We begin from the spatial-domain definition of Gaussian filtering, as given in Equation~(8) of the main text:
\begin{equation}
\bar{u}^{(t)}(\mathbf{x}) = (G_t * \bar{u}^{(0)})(\mathbf{x}) = \int_{\mathbb{R}^d} G_t(\mathbf{x} - \mathbf{y})\, \bar{u}^{(0)}(\mathbf{y})\, d\mathbf{y},
\label{eq:spatial_conv}
\end{equation}
where $G_t(\mathbf{x}) = \frac{1}{(4\pi t)^{d/2}} \exp\!\bigl(-\frac{\|\mathbf{x}\|^2}{4t}\bigr)$ is the isotropic Gaussian kernel with filtering scale $t$ and variance $2t$ per spatial dimension.
Taking the Fourier transform of both sides and applying the convolution theorem yields
\begin{equation}
\begin{aligned}
\mathcal{F}\{\bar{u}^{(t)}\}(k) 
&= 
\mathcal{F}\{G_t\}(k) \cdot \mathcal{F}\{\bar{u}^{(0)}\}(k) 
\\ &= 
\hat{G}_t(k)\, \hat{\bar{u}}^{(0)}(k),
\label{eq:fourier_filter}
\end{aligned}
\end{equation}
where $\hat{\cdot}$ denotes the Fourier transform and we adopt the convention $\mathcal{F}\{f\}(k) = \int f(\mathbf{x})\,e^{-2\pi i\,\mathbf{k}\cdot\mathbf{x}}\,d\mathbf{x}$.
The Fourier transform of the $d$-dimensional Gaussian kernel is
\begin{equation}
\hat{G}_t(k) = \exp\!\bigl(-4\pi^2 t \,k^2\bigr),
\label{eq:gaussian_ft}
\end{equation}
where $k = \|\mathbf{k}\|$ denotes the radial wavenumber.
Note that $\hat{G}_t(k)$ is real-valued and radially symmetric (a consequence of the isotropy of $G_t$), and satisfies $0 < \hat{G}_t(k) \leq 1$ for all $t \geq 0$.
For a statistically homogeneous and isotropic turbulent field, the kinetic energy spectrum is defined as the integral over the wavenumber shell:
\begin{equation}
E(k) = \frac{1}{2} \int_{|\boldsymbol{\xi}|=k} |\hat{u}(\boldsymbol{\xi})|^2 \, dS(\boldsymbol{\xi}),
\label{eq:energy_spectrum_def}
\end{equation}
where $dS(\boldsymbol{\xi})$ denotes the surface measure of the spherical shell $|\boldsymbol{\xi}| = k$.
Equivalently, in spherical coordinates $dS(\boldsymbol{\xi}) = k^{d-1} d\Omega$, yielding the shell-averaged form
$E(k) \propto k^{d-1} \, \mathbb{E}_{S^{d-1}(k)}[|\hat{u}|^2]$,
which for $d=2$ simplifies to $E(k) \propto k \, \mathbb{E}_{\theta}[|\hat{u}|^2]$.
Combining Equations~\eqref{eq:fourier_filter} and~\eqref{eq:energy_spectrum_def}, the time-dependent energy spectrum under Gaussian filtering is
\begin{equation}
\begin{aligned}
E^{(t)}(k) 
&= 
\frac{1}{2} \int_{|\boldsymbol{\xi}|=k} |\hat{\bar{u}}^{(t)}(\boldsymbol{\xi})|^2 \, dS(\boldsymbol{\xi}) 
\\ &= 
\frac{1}{2} \int_{|\boldsymbol{\xi}|=k} |\hat{G}_t(|\boldsymbol{\xi}|)|^2\, |\hat{\bar{u}}^{(0)}(\boldsymbol{\xi})|^2\, dS(\boldsymbol{\xi}).
\end{aligned}
\end{equation}
Since $\hat{G}_t(k)$ depends only on the radial wavenumber $k = \|\boldsymbol{\xi}\|$, it takes the constant value $|\hat{G}_t(k)|^2$ on the integration shell $|\boldsymbol{\xi}|=k$ and can be factored out of the surface integral:
\begin{equation}
\begin{aligned}
E^{(t)}(k) 
&= 
|\hat{G}_t(k)|^2 \cdot \frac{1}{2} \int_{|\boldsymbol{\xi}|=k} |\hat{\bar{u}}^{(0)}(\boldsymbol{\xi})|^2 \, dS(\boldsymbol{\xi}) 
\\ &= 
|\hat{G}_t(k)|^2 \, E^{(0)}(k).
\end{aligned}
\label{eq:filtered_spectrum}
\end{equation}
This result shows that the energy spectrum evolves purely multiplicatively under Gaussian filtering: each wavenumber is attenuated independently by the factor $|\hat{G}_t(k)|^2 = \exp(-8\pi^2 t k^2)$.
Since $|\hat{G}_t(k)|^2 \leq 1$ and decays exponentially with $k^2$, the filtering attenuates energy predominantly at high wavenumbers while approximately preserving low-wavenumber content. At the DC mode $k = 0$, $|\hat{G}_t(0)|^2 = 1$, so the spatial mean of the flow field remains exactly preserved.
This aligns with the scale-separation principle in LES: Gaussian filtering attenuates energy in a wavenumber-dependent manner, with negligible damping at the lowest wavenumbers and strong suppression at the highest, thereby preferentially preserving large-scale motions while filtering out fine-scale fluctuations. Unlike a sharp spectral cutoff that cleanly separates resolved and subgrid scales, Gaussian filtering provides a smooth, continuous attenuation whose spectral profile is governed by the exponential decay of $\hat{G}_t(k)$ with $k^2$.
In contrast, adding Gaussian noise $\boldsymbol{\epsilon} \sim \mathcal{N}(\mathbf{0}, \sigma^2 \mathbf{I})$ yields a corrupted field $\tilde{u}(\mathbf{x}) = u(\mathbf{x}) + \boldsymbol{\epsilon}(\mathbf{x})$.
In Fourier space, the noise acts additively:
\begin{equation}
\mathcal{F}\{\tilde{u}\}(k) = \hat{u}(k) + \hat{\boldsymbol{\epsilon}}(k),
\end{equation}
where $\hat{\boldsymbol{\epsilon}}(k)$ is also a complex Gaussian with zero mean and (for white noise) constant spectral density $\mathbb{E}[|\hat{\boldsymbol{\epsilon}}(k)|^2] \propto \sigma^2$ across all wavenumbers.
The corrupted energy spectrum is therefore
\begin{equation}
\begin{aligned}
E^{\text{noise}}(k) 
&= 
\frac{1}{2} \int_{|\boldsymbol{\xi}|=k} |\hat{u}(\boldsymbol{\xi}) + \hat{\boldsymbol{\epsilon}}(\boldsymbol{\xi})|^2 \, dS(\boldsymbol{\xi}) 
\\ &= 
E^{(0)}(k) + E^{\epsilon}(k) + \text{cross-term},
\end{aligned}
\label{eq:noise_spectrum_expanded}
\end{equation}
where $E^{\epsilon}(k)$ denotes the spectrum of the noise and the cross-term vanishes in expectation due to the statistical independence of $u$ and $\boldsymbol{\epsilon}$.
White noise contributes the same expected power per Fourier mode. Expressing both spectra as power per mode within each shell and taking $\mathbb{E}[|\hat{\boldsymbol{\epsilon}}(k)|^2] = \sigma^2$ in this normalization gives
\begin{equation}
\mathbb{E}\bigl[E^{\text{noise}}(k)\bigr] = E^{(0)}(k) + \sigma^2.
\label{eq:noise_spectrum}
\end{equation}
The expected noise floor in Equation~\eqref{eq:noise_spectrum} can dominate at high wavenumbers, where turbulent power has decayed. This motivates organizing the forward trajectory around the scale-selective attenuation in Equation~\eqref{eq:filtered_spectrum}.

Inverse Heat Dissipation and Blurring Diffusion Models also use Gaussian scale space~\cite{rissanen2023generativemodellinginverseheat,hoogeboom2023blurring}. In ProSGS, each filter width defines an LES resolution with a corresponding resolved training target. The reverse network reconstructs the increment discarded between adjacent levels, with structural supervision against the finer target at each step (Appendix~A.3).

\paragraph{Physical Properties Preserved by Gaussian Filtering.}
The clean Gaussian-filtered targets satisfy the following properties under the convolution assumptions above.

\begin{itemize}
    \item \textbf{Incompressibility:} For $\nabla \cdot u = 0$, convolution with $G_t$ commutes with the divergence operator: $\nabla \cdot (G_t * u) = G_t * (\nabla \cdot u) = 0$. The filtered velocity field thus remains divergence-free. For scalar fields (e.g., the Combustion benchmark), this constraint does not apply.

    \item \textbf{Mean-flow conservation:} $\int G_t(\mathbf{x}) \,d\mathbf{x} = 1$ ensures that the clean coarsest field retains the original spatial mean.

    \item \textbf{Scale-space consistency:} The semigroup property $G_{t_1 + t_2} = G_{t_1} * G_{t_2}$ relates any two clean levels by an increment in filter scale.
\end{itemize}

Fixed isotropic filtering can attenuate strongly anisotropic near-wall structures or sharp interfaces early in the hierarchy. The reverse network learns to restore the discarded details, so recovery of these features depends more heavily on their coverage in the training data.

\subsection{A.2 Progressive Inverse Filtering Across Scales}

We decompose reconstruction from the coarsest level into adjacent-scale tasks. Each task estimates the fluctuations attenuated between two known filtering levels.

\paragraph{Scale Locality of the Turbulent Cascade.}
In three-dimensional turbulence, nonlinear energy transfer is predominantly local in wavenumber space~\cite{sagaut2006large}. This motivates building reconstruction targets from neighboring scales. The Gaussian hierarchy itself describes attenuation of a given field. Each $\delta u^{(k)} = \bar{u}^{(k-1)} - \bar{u}^{(k)}$ is weighted by the difference between two smooth filter responses, so its spectral content can span neighboring bands.

\paragraph{Shared Content Between Adjacent Levels.}
Reconstructing a fine field from a coarse observation can admit multiple plausible realizations. Adjacent Gaussian-filtered fields retain similar low-wavenumber content, letting each reverse step focus on the difference between nearby resolutions.

\paragraph{Localized Learning Target.}
The two responses differ little at wavenumbers well below their roll-off and both suppress modes far above it. As a result, the increment focuses the learning signal near the range where filter attenuation changes.

\paragraph{Scale-Space Consistency.}
The Gaussian semigroup allows each clean level to be computed directly from the original field. Adding the true increments from $K$ to $1$ to the coarsest clean field recovers the original field by telescoping. For velocity fields, the reconstructed fine field provides a structural estimate of the SGS contribution, from which SGS stresses can be diagnosed by filtering products of velocity components. We evaluate the reconstructed fields and their statistics.

\paragraph{Why $K = 200$ Steps?}
Increasing $K$ reduces the differences between adjacent levels and increases the number of reverse updates. We use $K = 200$ logarithmically spaced steps with $t_{\min} = 0.00125$ and $t_{\max} = 50.0$. At the minimum scale the standard deviation $\sqrt{2t_{\min}} \approx 0.05$ grid units is well below the grid spacing. At the maximum scale the standard deviation increases to $10$ grid units, strongly attenuating fine fluctuations while preserving the DC component. The Cylinder validation sweep in Appendix~C.3 shows diminishing gains beyond $K = 200$. This setting requires 200 reverse updates per clip.

\subsection{A.3 Physical Validity of Intermediate States and Physics-Informed Regularization}

Each clean target $\bar{u}^{(t)} = G_t * \bar{u}^{(0)}$ is a flow field resolved at the corresponding LES filter scale. Its spectral and derivative properties provide a basis for supervising the reverse prediction at that scale.

\paragraph{Spectral Consistency.}
From Appendix~A.1, the filtered spectrum is
\begin{equation}
E^{(t)}(k) = \exp(-8\pi^2 t k^2)\, E^{(0)}(k).
\label{eq:intermediate_spectrum}
\end{equation}
When $8\pi^2 t k^2 \ll 1$, the transfer function is close to one and the original power-law spectrum is approximately retained at those wavenumbers. The total resolved kinetic energy $\mathcal{K}(t) = \int_0^\infty \exp(-8\pi^2 t k^2) E^{(0)}(k) dk$ is nonincreasing in $t$. Its decrease measures energy attenuated by coarse-graining at each scale.

\paragraph{Vortical Structure Preservation.}
Vorticity $\boldsymbol{\omega} = \nabla \times \boldsymbol{u}$ commutes with convolution, giving
\begin{equation}
\bar{\boldsymbol{\omega}}^{(t)} = G_t * \boldsymbol{\omega}^{(0)},
\label{eq:vorticity_filtered}
\end{equation}
since $G_t$ is a scalar kernel. The enstrophy, defined as $\mathcal{E}(t) = \frac{1}{2} \int |\bar{\boldsymbol{\omega}}^{(t)}|^2 d\mathbf{x}$, satisfies $\mathcal{E}(t) \propto \int_0^\infty k^2 E^{(t)}(k) dk$ (up to the normalization convention of the energy spectrum in Equation~\ref{eq:energy_spectrum_def})~\cite{sagaut2006large}:
\begin{equation}
\mathcal{E}(t) = \int_0^\infty k^2 \exp(-8\pi^2 t k^2)\, E^{(0)}(k)\, dk.
\label{eq:enstrophy_filtered}
\end{equation}
The $k^2$ weighting amplifies high-wavenumber contributions, so $\mathcal{E}(t)$ decays faster with $t$ than $\mathcal{K}(t)$, reflecting that enstrophy is concentrated at small scales. Being isotropic and linear, Gaussian filtering suppresses small-scale oscillations while maintaining the coherent large-scale organization of vortical structures, and the relative ordering of vortical intensity ($\mathcal{E}(t_1) > \mathcal{E}(t_2)$ for $t_1 < t_2$) is maintained across scales.

\paragraph{Dissipative Structure Preservation.}
The viscous term $\nu \nabla^2 \boldsymbol{u}$ dominates at small scales. By commutativity,
\begin{equation}
\nabla^2 \bar{\boldsymbol{u}}^{(t)} = G_t * \nabla^2 \bar{\boldsymbol{u}}^{(0)},
\qquad
\bar{S}_{ij}^{(t)} = G_t * S_{ij}^{(0)},
\label{eq:laplacian_filtered}
\end{equation}
where $S_{ij} = \frac{1}{2}(\partial_i u_j + \partial_j u_i)$ is the strain-rate tensor. The resolved dissipation at scale $t$ is $\mathcal{D}(t) = 2\nu \int_0^\infty k^2 E^{(t)}(k) dk$, sharing the same $k^2$-weighted spectral form as enstrophy (differing only by $2\nu$). As $t$ increases, $\mathcal{D}(t)$ decreases, reflecting the progressive removal of dissipative-scale contributions.

\paragraph{Role of Physics-Informed Losses.}
The reconstruction loss penalizes pointwise error. The three complementary terms in Table~\ref{tab:loss_hierarchy} target spectral and derivative errors that can be hard to distinguish from pointwise scores alone. These terms can regularize field predictions at any resolution. The LES hierarchy supplies a clean target for applying them at each reverse level.

\begin{table*}[t]
\centering
\begin{tabular}{p{2.2cm}p{4.5cm}p{3cm}p{3.6cm}}
\toprule
\textbf{Loss} & \textbf{Matched Representation} & \textbf{Related Quantity} & \textbf{Structure Encouraged} \\
\midrule
$\mathcal{L}_{\text{freq}}$ & Complex Fourier coefficients & Energy spectrum & Energy distribution across scales \\
\midrule
$\mathcal{L}_{\text{grad}}$ & Velocity gradients $\nabla u$ & Vorticity and strain & Vortex cores and shear \\
\midrule
$\mathcal{L}_{\text{lap}}$ & Laplacian $\nabla^2 u$ & Viscous term & Thin dissipative structures \\
\bottomrule
\end{tabular}
\caption{Hierarchy of physics-informed regularization terms.}
\label{tab:loss_hierarchy}
\end{table*}

\paragraph{$\mathcal{L}_{\text{freq}}$ and the Energy Spectrum.}
On a discrete grid, let $\hat{u}_{\mathbf{k}} = \mathcal{F}\{u\}_{\mathbf{k}}$ be the Fourier coefficient at wavenumber vector $\mathbf{k}$. The shell energy $E(k)$ sums the squared Fourier amplitudes for modes with magnitude in $(k-\frac{1}{2}, k+\frac{1}{2}]$.
\begin{equation}
E(k) \;=\; \frac{1}{2}\!\! \sum_{k - \frac{1}{2} < \|\mathbf{k}\| \leq k + \frac{1}{2}}\!\! |\hat{u}_{\mathbf{k}}|^2.
\label{eq:discrete_spectrum}
\end{equation}
Matching every Fourier coefficient also matches the shell energies. Phase differences can change the spatial arrangement of the field while leaving its spectrum unchanged. The loss therefore penalizes differences in complex coefficients directly.
\begin{equation}
\mathcal{L}_{\text{freq}} = \big\| \mathrm{RFFT}(\bar{u}^{(k-1)}) - \mathrm{RFFT}(\bar{u}_{\text{pred}}) \big\|_1,
\label{eq:loss_freq}
\end{equation}
Here $\bar{u}_{\text{pred}} = \bar{u}^{(k)} + f_\theta(\bar{u}^{(k)}, k)$. The $\ell_1$ penalty reduces the relative weight of large coefficient errors across the range of turbulent amplitudes. We report energy spectrum error separately using the metric in Appendix~C.5.

\paragraph{$\mathcal{L}_{\text{grad}}$ and Vortical Structure.}
Vorticity is \emph{defined} as the curl of velocity: $\boldsymbol{\omega} = \nabla \times u$. In index notation,
\begin{equation}
\omega_k = \epsilon_{ijk}\,\partial_i u_j,
\label{eq:vorticity_def}
\end{equation}
where $\epsilon_{ijk}$ is the Levi-Civita symbol. Every component of $\boldsymbol{\omega}$ is a linear combination of entries of the velocity gradient tensor $\partial_i u_j$. In 2D, the sole vorticity component is $\omega = \partial_x v - \partial_y u$; in 3D, $\omega_x = \partial_y w - \partial_z v$, $\omega_y = \partial_z u - \partial_x w$, $\omega_z = \partial_x v - \partial_y u$. The full tensor also contains the strain rate $S_{ij} = \frac{1}{2}(\partial_i u_j + \partial_j u_i)$, which governs energy dissipation. Since $\boldsymbol{\omega}$ and $S_{ij}$ together exhaust all degrees of freedom in $\partial_i u_j$, matching every component of $\nabla u$ is necessary and sufficient for matching both vorticity and strain rate. We define
\begin{equation}
\mathcal{L}_{\text{grad}} = \sum_{i=1}^d \big\| \nabla_i \bar{u}^{(k-1)} - \nabla_i \bar{u}_{\text{pred}} \big\|_1,
\label{eq:loss_grad}
\end{equation}
Here $\nabla_i$ is computed via second-order central differences. Turbulent velocity gradients are intermittent and heavy-tailed~\cite{sagaut2006large}, which motivates the $\ell_1$ penalty on gradient errors.

\paragraph{$\mathcal{L}_{\text{lap}}$ and Dissipative Structure.}
The local viscous dissipation rate is $\varepsilon = 2\nu S_{ij}S_{ij}$. For incompressible flow on a periodic or no-slip domain $\Omega$, the cross term $\partial_i u_j\,\partial_j u_i$ integrates to zero. Denoting the domain average by $\langle\cdot\rangle_\Omega$, we obtain
\begin{equation}
\langle\varepsilon\rangle_\Omega = \nu\,\big\langle\|\nabla u\|_F^2\big\rangle_\Omega.
\label{eq:dissipation_rate}
\end{equation}
Integration by parts gives the corresponding integrated relation
\begin{equation}
\begin{aligned}
\int_{\Omega} \varepsilon \, d\mathbf{x}
&= 
\nu\! \int_{\Omega} \partial_i u_j\,\partial_i u_j \, d\mathbf{x}
\\ &= 
-\nu\! \int_{\Omega} u_j\,\partial_i^2 u_j \, d\mathbf{x}
\\ &= 
-\nu\! \int_{\Omega} u \cdot \nabla^2 u \, d\mathbf{x}.
\end{aligned}
\label{eq:dissipation_ibp}
\end{equation}
This relation connects the Laplacian to integrated viscous dissipation. In Fourier space, $\mathcal{F}\{\nabla^2 u\} = -(2\pi\|\mathbf{k}\|)^2 \hat{u}$, so the Laplacian amplifies high-wavenumber differences in proportion to $\|\mathbf{k}\|^2$. Matching it at the target scale encourages recovery of thin shear layers and other dissipative-scale features.
\begin{equation}
\mathcal{L}_{\text{lap}} = \big\| \mathbf{K}_{\text{Lap}} * \bar{u}^{(k-1)} - \mathbf{K}_{\text{Lap}} * \bar{u}_{\text{pred}} \big\|_1,
\label{eq:loss_lap}
\end{equation}
where $\mathbf{K}_{\text{Lap}}$ is the discrete Laplacian kernel (5-point stencil in 2D, 7-point in 3D).

\paragraph{Weighting and Training.}
Weights $w_{\text{grad}} = 0.5$, $w_{\text{freq}} = 0.1$, $w_{\text{lap}} = 0.05$ are set via grid search on the Cylinder validation set (see Appendix~C.3 for the full sweep). During training, the filtering level $k$ is sampled independently per batch element; the semigroup property $\bar{u}^{(k)} = G_{t_k} * \bar{u}^{(0)}$ enables direct construction without recursive filtering.

\subsection{A.4 Role of Noise Injection}

Gaussian filtering supplies the primary degradation. The forward training input adds $\sigma_{\mathrm{noise}}\boldsymbol{\epsilon}$ to the clean target, with $\boldsymbol{\epsilon}\sim\mathcal{N}(\mathbf{0},\mathbf{I})$. This gives a nondegenerate Gaussian marginal at level $k$, with mean $G_{t_k} * \bar{u}^{(0)}$ and covariance $\sigma_{\mathrm{noise}}^2\mathbf{I}$.

\paragraph{Noise Scale.}
The noise amplitude is $\sigma_{\mathrm{noise}} = 0.05$, so its variance is $2.5 \times 10^{-3}$, or $0.25\%$ of the variance of the standardized input before filtering. With the per-mode normalization in Appendix~A.1 and radial wavenumber $\kappa$, the expected spectrum is
\begin{equation}
\mathbb{E}\!\left[E^{(k)}_{\text{noisy}}(\kappa)\right]
= |\hat{G}_{t_k}(\kappa)|^2 E^{(0)}(\kappa)
  + \sigma_{\mathrm{noise}}^2.
\label{eq:noisy_spectrum_a4}
\end{equation}
The noise adds a flat floor whose relative contribution can become larger where filtering strongly attenuates the signal. At $t_{\max} = 50.0$, the clean spectral power is attenuated by a factor of $e^{-1}$ at $\kappa = (8\pi^2 t_{\max})^{-1/2} \approx 0.016$ grid$^{-1}$ and more strongly at higher wavenumbers. Individual perturbations can change the spatial mean and divergence. The preservation properties in Appendix~A.1 hold for the clean convolution targets.

\paragraph{Training and Sampling.}
At a fixed scale, deterministic filtering of a given input yields a single clean field. The additive perturbation spreads the training inputs around that field while keeping the supervision tied to the clean finer level. The training sweep found similar reconstruction quality for $\sigma_{\mathrm{noise}}$ in $[0.01, 0.1]$, with less stable training below this interval and visible high-wavenumber artifacts above it. We use the same scale, $\sigma_{\mathrm{sample}} = 0.05$, for the Gaussian perturbations in the reverse updates.

\subsection{A.5 Sampling Prior and Reverse Process}

\paragraph{Sampling Prior.}
The reverse process starts from a coarse trajectory $\bar{u}^{(K)}$ sampled from a prior built from coarsely filtered training clips. The first ground-truth frame is the only test observation. It guides the prior draw and the reverse updates (Appendix~C.7). The \texttt{prior\_type} flag selects one of three parameterizations.

\textbf{Empirical Prior.} A non-parametric distribution storing $N$ real $\bar{u}^{(K)}$ clips from the training set:
\begin{equation}
\begin{aligned}
p_{\text{emp}}(\bar{u}^{(K)}) 
&= \frac{1}{N}\sum_{i=1}^{N} \delta\big(\bar{u}^{(K)} - \bar{u}^{(K,i)}\big), \, 
\\ \bar{u}^{(K,i)} 
&= G_{t_K} * \bar{u}^{(0,i)}.
\end{aligned}
\label{eq:empirical_prior}
\end{equation}
The unconditional empirical prior samples uniformly with replacement from a buffer that holds up to \texttt{max\_clips} training clips (default $200$). Sampling complete clips retains the spatial, temporal, and cross-channel organization of the coarse training fields. For conditional generation, we use the spatial mean of the observed frame as a guide $\bar{u}_{\text{guide}}$. We compute first-frame mean distances $d_i = \| \text{mean}(\bar{u}^{(K,i)}[f_0]) - \text{mean}(\bar{u}_{\text{guide}}[f_0]) \|_2$ and select the top-$k$ nearest training clips. The final draw uses weights $P(\text{select } i) = \exp(-d_i / \tau) / \sum_{j \in \text{top-}k} \exp(-d_j / \tau)$ with temperature $\tau$.

\textbf{Diagonal Gaussian Prior.} An independent per-pixel Gaussian estimated via Welford's single-pass algorithm~\cite{welford1962note}:
\begin{equation}
\begin{aligned}
p_{\text{gauss}}\big(\bar{u}^{(K)}\big)
\!=\! \prod_{c,h,w}\! \mathcal{N}(\bar{u}^{(K)}[c,h,w] \,|\, \mu[c,h,w],\, \sigma^2[c,h,w]),
\end{aligned}
\label{eq:gaussian_prior}
\end{equation}
with $\mu = \mathbb{E}[\bar{u}^{(K)}]$, $\sigma = \sqrt{\text{Var}[\bar{u}^{(K)}]}$ computed per pixel. Welford's update ($\delta = x^{(n)} - \mu^{(n-1)}$, $\mu^{(n)} = \mu^{(n-1)} + \delta/n$, $M_2^{(n)} = M_2^{(n-1)} + \delta \cdot (x^{(n)} - \mu^{(n)})$, $\sigma^2 = M_2/(N-1)$) requires a single dataset pass. The temporal dimension is pooled. Optional Gaussian smoothing ($\texttt{smooth\_sigma} > 0$) suppresses pixel-scale discontinuities. Conditional sampling uses DC Shift: $\bar{u}^{(K)\prime}[c,t,h,w] = \bar{u}^{(K)}[c,t,h,w] + (\text{mean}(\bar{u}_{\text{guide}}[f_0,c]) - \text{mean}(\bar{u}^{(K)}[c,f_0]))$. The diagonal approximation is justified by the spatial smoothness of coarsest-level fields after deep filtering; it captures marginal statistics while trading spatial covariance for tractability.

\textbf{PCA Low-Rank Gaussian Prior.} A low-rank Gaussian capturing dominant spatial correlation modes. Let $D = C \times H \times W$; vectorize each $\bar{u}^{(K)}$ and form the centered data matrix $\mathbf{X}_{\text{centered}} \in \mathbb{R}^{N \times D}$ with SVD $\mathbf{X}_{\text{centered}} = \mathbf{U}\mathbf{S}\mathbf{V}^T$. Retaining the top $k$ components:
\begin{equation}
\begin{aligned}
p_{\text{pca}}(\bar{u}^{(K)}) &= \mathcal{N}\big(\text{vec}(\bar{u}^{(K)}) \;\big|\; \boldsymbol{\mu},\; \mathbf{V}_{[:k]} \boldsymbol{\Sigma}_k \mathbf{V}_{[:k]}^T\big), 
\\ \boldsymbol{\Sigma}_k &= \text{diag}\!\left(\frac{s_1^2}{N-1}, \ldots, \frac{s_k^2}{N-1}\right),
\end{aligned}
\label{eq:pca_prior}
\end{equation}
equivalent to sampling $\text{vec}(\bar{u}^{(K)}) = \boldsymbol{\mu} + \mathbf{V}_{[:k]} \mathbf{z}$ with $\mathbf{z} \sim \mathcal{N}(\mathbf{0}, \boldsymbol{\Sigma}_k)$. The explained variance ratio is $\sum_{j=1}^{k} s_j^2 / \sum_{j=1}^{r} s_j^2$. Temporal dimension is pooled; conditional sampling uses the same DC Shift as the diagonal Gaussian prior.

Among the three, the empirical prior is most expressive but storage-limited; the diagonal Gaussian is most efficient but discards spatial covariance; the PCA prior balances both by capturing leading correlation modes at rank-$k$ cost. We use the empirical prior by default; the other two are available as configurable options.

\paragraph{Reverse Sampling Noise.}
The adjacent-scale reconstruction loss trains $f_\theta$ to predict the increment from a noise-augmented input. The predicted increment sets the mean update in the reverse transition, which adds a fresh Gaussian draw with fixed scale $\sigma_{\mathrm{sample}} = \sigma_{\mathrm{noise}} = 0.05$.
\begin{equation}
\bar{u}^{(k-1)} = \bar{u}^{(k)} + f_\theta(\bar{u}^{(k)}, k) + \sigma_{\mathrm{sample}}\boldsymbol{\epsilon}, \quad \boldsymbol{\epsilon} \sim \mathcal{N}(\mathbf{0}, \mathbf{I}).
\label{eq:reverse_step}
\end{equation}

Composing these updates from the sampled coarse trajectory defines the distribution of generated fields. In conditional sampling, the update uses the guided intermediate field and the noise is applied to the frames following the observed frame (Appendix~C.7). The reported evaluations use this stochastic procedure. In the sampling sweep, $\sigma_{\mathrm{sample}}$ values in $[0.01, 0.1]$ gave similar reconstruction quality, with occasional instability below the interval and spectral artifacts above it. The ensemble PDFs and JSD measure pooled marginal agreement with the ground truth.


\begin{figure}[t]
    \centering
    \includegraphics[width=1\columnwidth]{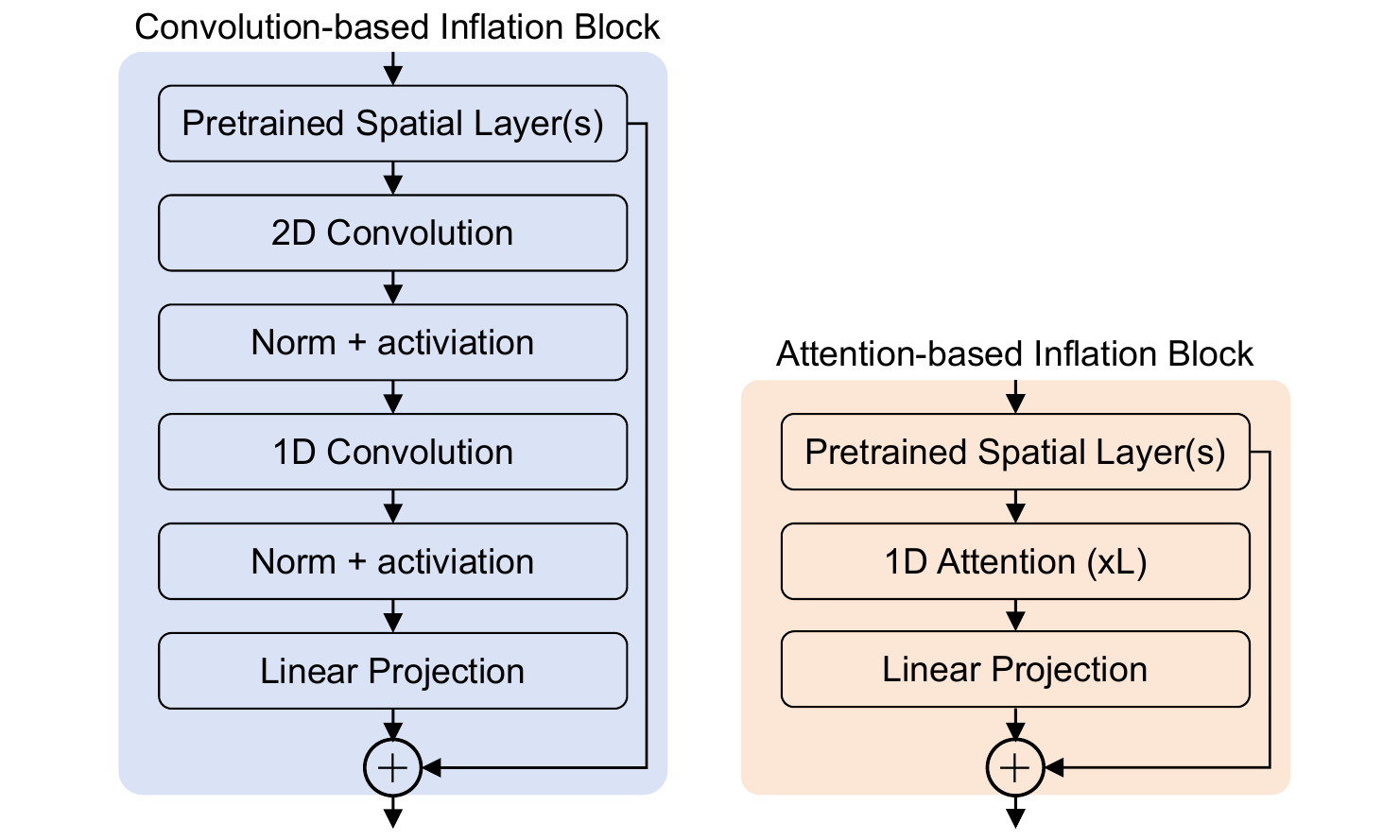}
    \caption{Spatiotemporal inflation of the pretrained spatial U-Net.}
    \label{fig:inflation_block}
\end{figure}

\section{Appendix B}

We adopt the inflation strategy from Lumiere~\cite{10.1145/3680528.3687614} to extend the pretrained spatial U-Net into a spatiotemporal model. The complete U-Net architecture and the locations of the inserted temporal modules are illustrated in Figure~2 of the main text. Here, we describe the detailed structures of the newly introduced temporal modules, including convolution-based temporal blocks (\texttt{conv\_module}), attention-based temporal blocks (\texttt{attn\_module}), and temporal resizing modules (\texttt{downsample\_module} and \texttt{upsample\_module}).

\paragraph{Convolution-based Temporal Module.}
At each resolution level except the coarsest level, we insert a convolution-based temporal module after each spatial convolution block. As shown in Figure~\ref{fig:inflation_block}, the module follows a factorized space-time design. Given features produced by the pretrained spatial layers, the temporal module first applies a spatial convolution, followed by normalization and activation, and then performs a 1D temporal convolution along the time dimension. Another normalization and activation layer is applied before a linear projection, and the output is added to the original feature through a residual connection.
This factorized design separates spatial and temporal modeling, enabling efficient temporal feature learning while preserving the pretrained spatial representation. Compared with full 3D convolutions, it introduces fewer additional parameters and reduces computational overhead, while providing stronger temporal modeling capability than using temporal convolutions alone.

\paragraph{Attention-based Temporal Module.}
At the coarsest spatial resolution, where the feature map is highly compressed, we replace convolution-based temporal modeling with attention-based temporal modules. As illustrated in Figure~\ref{fig:inflation_block}, the module takes features from the pretrained spatial layers and applies 1D temporal attention (\texttt{1D Attention (xL)}) along the temporal dimension. The attended features are then processed by a linear projection and combined with the input through a residual connection.
Temporal attention is only applied at the lowest spatial resolution because its computational complexity grows quadratically with the number of frames. Operating on compressed feature maps allows multiple temporal attention layers to be introduced with limited additional computational cost. These modules are inserted after the corresponding spatial attention blocks at the bottleneck of the U-Net.

\paragraph{Temporal Down- and Up-Sampling Modules.}
To enable temporal feature propagation across different resolutions, we insert temporal resizing modules at selected locations following the pretrained spatial resizing operations. Specifically, \texttt{downsample\_module} and \texttt{upsample\_module} are inserted after the corresponding spatial down-sampling and up-sampling stages where temporal resolution changes are required. These modules operate only along the temporal dimension and are initialized as nearest-neighbor interpolation operators, providing a stable initialization while allowing the temporal resolution hierarchy to be optimized during fine-tuning.

\section{Appendix C}

\subsection{C.1 Dataset Specifications}

Table~\ref{tab:datasets} summarizes the four benchmarks. All follow their original training, validation, and test splits.

\begin{table*}[t]
\centering
\begin{tabular}{lcccc}
\toprule
\textbf{Dataset} & \textbf{Spatial Resolution} & \textbf{Variables} & \textbf{Time Steps per Trajectory} & \textbf{Number of Trajectories} \\
\midrule
Cylinder   & $64 \times 128$ (2D)  & $u, v$      & 3990  & 92 \\
Foil       & $128 \times 256$ (2D)  & $u, v$      & 3990  & 99 \\
Combustion & $128 \times 128$ (2D)  & OH intensity & 	2001  & 30 \\
PoolFire   & $80 \times 80 \times 200$ (3D) & $u, v, w$  & 101  & 15 \\
\bottomrule
\end{tabular}
\caption{Dataset specifications. All benchmarks follow their original training, validation, and test splits. Cylinder and Foil are 2D two-component velocity fields; Combustion is a 2D scalar OH chemiluminescence intensity field; PoolFire originally contains 3D nine-component fields (velocity $u,v,w$, species CH$_4$/CO$_2$/H$_2$O/O$_2$, temperature $T$, density $\rho$); for this study we retain only the three velocity components $(u,v,w)$ as our focus is fluid dynamics.}
\label{tab:datasets}
\end{table*}

\paragraph{Preprocessing.}
All fields are standardized via per-variable z-score normalization (zero mean, unit variance) using statistics computed from the training set. For spatiotemporal training, overlapping temporal clips of length $T$ are extracted with stride 1.

\subsection{C.2 Implementation Details}

\begin{itemize}
    \item \textbf{Hardware:} Single NVIDIA A40 GPU (48~GB VRAM). Mixed-precision training (bfloat16).
    \item \textbf{Filtering parameters:} $K = 200$, logarithmically spaced $t_k$ with $t_{\min} = 0.00125$ and $t_{\max} = 50.0$ for all benchmarks.
    \item \textbf{Noise scales:} $\sigma_{\text{noise}} = \sigma_{\text{sample}} = 0.05$.
    \item \textbf{Logarithmic spacing rationale.} The Gaussian roll-off wavenumber is proportional to $t^{-1/2}$, so logarithmic spacing in $t$ distributes the filter roll-offs uniformly on a log-wavenumber axis.
    \item \textbf{Inference.} ProSGS starts from a sampled coarse clip (Appendix~A.5). At each reverse step, the network receives the current field and filtering index. The observed first frame guides the construction of the current field (Appendix~C.7). We generate each 2D evaluation clip jointly and roll out PoolFire in eight-frame blocks.
\end{itemize}

Our model, ProSGS, adopts a two-stage training strategy. In the first stage (spatial pretraining), a KarrasUnet learns multi-scale spatial structures on single-frame physical fields. In the second stage (spatiotemporal inflation), the pretrained spatial backbone is extended to the temporal dimension using the MPLumiere / Lumiere3DVolume framework~\cite{10.1145/3680528.3687614}: the spatial weights are frozen and only the newly inserted temporal modules are trained.

For a clean field $\bar{u}^{(0)}$, the training input at level $k$ is $G_{t_k} * \bar{u}^{(0)} + \sigma_{\text{noise}}\boldsymbol{\epsilon}$. The network predicts a residual from this input and is supervised against the clean finer-scale target. At inference, the residual gives the mean update, and Equation~\eqref{eq:reverse_step} adds the prescribed sampling noise.

All models are optimized using Adam with an initial learning rate of $1 \times 10^{-2}$ and cosine annealing (with $\texttt{eta\_min} = 10^{-7}$). Gradient clipping is applied at $\texttt{max\_grad\_norm} = 1.0$. Batch sizes are 16 for spatial pretraining and 4 for spatiotemporal fine-tuning, with each stage trained for 30K iterations. The loss function combines an L1 base loss with physics-informed regularization: $\mathcal{L}_{\text{total}} = \mathcal{L}_{\text{spatial}} + 0.5\mathcal{L}_{\text{grad}} + 0.1\mathcal{L}_{\text{freq}} + 0.05\mathcal{L}_{\text{lap}}$, with weights matching the hyperparameter sweep in C.3. Input normalization uses per-channel z-score standardization.

\paragraph{Cylinder.}
2-channel velocity fields $(u, v)$ at resolution $64 \times 128$ (see Table~\ref{tab:datasets}).

Stage 1 (spatial pretraining): KarrasUnet (EDM-style, 2D) with $\texttt{dim} = 192$, $\texttt{dim\_max} = 768$, 3 downsampling levels (8$\times$ spatial compression), 4 residual blocks per level, self-attention at $16 \times 16$ and $8 \times 8$, dropout $0.1$, SiLU activation. Total parameters $\approx$ 299M.

Stage 2 (spatiotemporal inflation): MPLumiere with frozen KarrasUnet spatial backbone ($\texttt{dim} = 192$, $\texttt{dim\_max} = 768$). Temporal convolutions at downs.3, downs.8, downs.13, downs.18, ups.0, ups.6, ups.12, ups.18; temporal attention at mids.0; temporal downsampling at downs.9, downs.14; temporal upsampling at ups.5, ups.0. Temporal chunk size 64 frames. Trainable temporal parameters $\approx$ 30.8M.

\paragraph{Foil.}
2-channel velocity fields $(u, v)$ at resolution $128 \times 256$ (see Table~\ref{tab:datasets}).

Stage 1: identical KarrasUnet architecture as Cylinder. Stage 2: same MPLumiere architecture and temporal injection positions as Cylinder, with temporal chunk size 32 frames.

\paragraph{Combustion (2D Real Combustion Experiment).}
1-channel scalar field (OH chemiluminescence intensity) at resolution $128 \times 128$ (see Table~\ref{tab:datasets}).

Stage 1: same KarrasUnet as Cylinder but with $\texttt{channels} = 1$. Stage 2: same MPLumiere as Cylinder, temporal chunk size 32 frames.

\paragraph{PoolFire (3D Pool Fire Combustion).}
The original PoolFire dataset contains 9-channel physical fields---$u$, $v$, $w$ (velocity); CH$_4$, CO$_2$, H$_2$O, O$_2$ (species mass fractions); $T$ (temperature); $\rho$ (density)---at resolution $80 \times 80 \times 200$. As this study focuses on fluid dynamics, we retain only the 3 velocity components $(u, v, w)$ (see Table~\ref{tab:datasets}).

Stage 1 (spatial pretraining): KarrasUnet3DVolume with isotropic 3D convolutions, $\texttt{dim} = 64$, $\texttt{dim\_max} = 256$, 3 isotropic downsampling levels, 3 residual blocks per level, 3D self-attention at $10 \times 10$ ($\texttt{attn\_dim\_head} = 32$), dropout $0.1$. Input normalization uses per-channel z-score standardization.

Stage 2 (spatiotemporal inflation): Lumiere3DVolume with frozen KarrasUnet3DVolume backbone ($\texttt{dim} = 64$, $\texttt{dim\_max} = 256$, 3 residual blocks per level). 3D self-attention at $10 \times 10$. Temporal convolutions at downs.4, downs.10, ups.2, ups.8; temporal attention at mids.0. Temporal chunk size 8 frames. Due to the short temporal chunk, temporal down/up-sampling is omitted. At inference, multi-round autoregressive rollout is employed to generate 32-step sequences.

\subsection{C.3 Hyperparameter Analysis}

All sweeps conducted on the Cylinder validation set.

\paragraph{Number of Filtering Levels $K$.}
Evaluated at $K \in \{50, 100, 150, 200, 250\}$. Larger $K$ provides finer scale discretization and consistently improves reconstruction quality, as each step reconstructs a smaller, more localized SGS increment. Gains diminish beyond $K = 200$. We use $K = 200$ as the accuracy-efficiency trade-off.

\paragraph{Filtering Range.}
The minimum scale $t_{\min} = 0.00125$ gives a Gaussian standard deviation $\sqrt{2t_{\min}} \approx 0.05$ grid units. The maximum scale $t_{\max} = 50.0$ yields $\sqrt{2t_{\max}} = 10$ grid units, strongly attenuating fine-scale fluctuations while retaining large-scale variation. We hold both endpoints fixed across benchmarks.

\paragraph{Loss Weights.}
Swept $w_{\text{freq}} \in \{0.01, 0.05, 0.1, 0.2\}$, $w_{\text{grad}} \in \{0.1, 0.5, 1.0\}$, $w_{\text{lap}} \in \{0.01, 0.05, 0.1\}$. The chosen values $(w_{\text{freq}} = 0.1,\; w_{\text{grad}} = 0.5,\; w_{\text{lap}} = 0.05)$ provide the best pointwise-physical trade-off. $w_{\text{grad}} \geq 1.0$ over-constrains gradients, suppressing sharp vortical structures. $w_{\text{freq}} \geq 0.2$ causes spectral overfitting (accurate spectra, degraded spatial localization). $w_{\text{lap}} > 0.1$ introduces grid-scale oscillations from amplification of discretization noise.

\subsection{C.4 Baseline Configurations}

All baselines follow their official implementations with recommended hyperparameters. Table~\ref{tab:baseline_weights} summarizes the weight source for each baseline and benchmark. Our comparison covers representative neural operators and spatiotemporal diffusion models. PDE-Refiner~\cite{lippe2023pderefiner} addresses high-frequency recovery by iteratively denoising one-step forecasts in long rollouts.

\begin{table}[ht]
\centering
\small
\setlength{\tabcolsep}{4pt}
\begin{tabular}{lcccc}
\toprule
\textbf{Method} & \textbf{Cylinder} & \textbf{Foil} & \textbf{Combustion} & \textbf{PoolFire} \\
\midrule
FNO        & Official & Official & Official & Retrained \\
Transolver & Official & Official & Official & Retrained \\
DPOT       & Official & Official & Official & Retrained \\
WDNO       & Official & Official & Official & Retrained \\
CoNFiLD    & Retrained & Retrained & Retrained & Retrained \\
\bottomrule
\end{tabular}
\caption{Weight source for each baseline--benchmark pair. FNO, Transolver, DPOT, and WDNO use official pretrained weights on Cylinder, Foil, and Combustion, and are retrained from scratch on PoolFire. CoNFiLD is retrained from scratch on all benchmarks.}
\label{tab:baseline_weights}
\end{table}

All methods use the same data splits and evaluation windows of 64 frames for Cylinder and 32 frames for the other datasets. ProSGS and CoNFiLD use the first ground-truth frame, with diffusion posterior sampling for CoNFiLD. FNO, Transolver, DPOT, and WDNO receive 20 ground-truth context frames and forecast in 20-frame autoregressive blocks. The last context frame is the first frame of the evaluation window.

The benchmark comparison evaluates complete systems with their respective architectures and checkpoints. The 2D ProSGS model has approximately 330M parameters, including the temporal modules. DPOT-L has approximately 0.5B. Appendix~C.6 describes the shared-backbone comparisons.

\paragraph{FNO.}
Fourier Neural Operator~\cite{li2020fourier} with the official configuration from RealPDEBench~\cite{hu2026realpdebenchbenchmarkcomplexphysical} and REALM~\cite{mao2026benchmarkingneuralsurrogatesrealistic}.
\paragraph{Transolver.}
A Fast Transformer Solver for PDEs on General Geometries~\cite{wu2024transolverfasttransformersolver} with the official configuration from RealPDEBench~\cite{hu2026realpdebenchbenchmarkcomplexphysical} and REALM~\cite{mao2026benchmarkingneuralsurrogatesrealistic}.
\paragraph{DPOT-L.}
Auto-Regressive Denoising Operator Transformer for Large-Scale PDE Pre-Training (Large)~\cite{hao2024dpotautoregressivedenoisingoperator} with the official configuration from RealPDEBench~\cite{hu2026realpdebenchbenchmarkcomplexphysical} and REALM~\cite{mao2026benchmarkingneuralsurrogatesrealistic}.
\paragraph{WDNO.}
Wavelet Diffusion Neural Operator~\cite{hu2025wavelet} with the official configuration from RealPDEBench~\cite{hu2026realpdebenchbenchmarkcomplexphysical} and REALM~\cite{mao2026benchmarkingneuralsurrogatesrealistic}.

\paragraph{CoNFiLD.}
CoNFiLD~\cite{du2024conditional} is trained in two stages.

\emph{Stage 1 (Conditional Neural Field):} SIREN-based autodecoder with FiLM conditioning ($\texttt{SIRENAutodecoder\_film}$), latent dimension $\texttt{hidden\_size}=128$, 10 hidden layers each with 128 features. Trained for 200 epochs with batch size 128 using AdamW (NF learning rate $1 \times 10^{-4}$, latent code learning rate $1 \times 10^{-5}$), cosine annealing with 5-epoch warmup, and weight decay $1 \times 10^{-4}$.

\emph{Stage 2 (Latent Diffusion):} DDPM with cosine noise schedule, 1,000 diffusion steps. The latent-space U-Net is a 2D architecture with 128 base channels, 2 residual blocks per level, 4 attention heads with 64 head channels, and attention applied at resolutions $32 \times 32$, $16 \times 16$, and $8 \times 8$. The diffusion operates on latent windows of size $128 \times 128$ (matching the latent dimension). Training uses learning rate $5 \times 10^{-5}$, batch size 16, EMA decay rate 0.9999, and checkpoint saving every 10,000 iterations. CoNFiLD is retrained from scratch on all four benchmarks.

\subsection{C.5 Evaluation Metric Definitions}

\paragraph{Pointwise Accuracy.}
Pointwise metrics use one generated or predicted trajectory per test case. Let $N$ count spatial grid points across the predicted time steps.
\begin{align}
\text{MAE} &= \frac{1}{N} \sum_{i=1}^{N} |u_{\text{pred},i} - u_{\text{gt},i}|, \\
\text{RMSE} &= \sqrt{\frac{1}{N} \sum_{i=1}^{N} (u_{\text{pred},i} - u_{\text{gt},i})^2}, \\
\text{Rel. } L_2 &= \frac{\|u_{\text{pred}} - u_{\text{gt}}\|_2}{\|u_{\text{gt}}\|_2}.
\end{align}

\paragraph{Physical Fidelity.}
Energy Spectrum Error:
\begin{equation}
\text{Energy Spec.} = \frac{1}{N_k} \sum_{j=1}^{N_k} \big|E_{\text{pred}}(k_j) - E_{\text{gt}}(k_j)\big|,
\end{equation}
Here $E(k) = \frac{1}{2} \sum_{k-0.5 \leq \|\mathbf{k}\| < k+0.5} |\hat{u}(\mathbf{k})|^2$ aggregates the energy of Fourier modes within each shell.

Vorticity Error (not applicable to Combustion, a scalar field):
\begin{equation}
\text{Vorticity} = \frac{\big\| |\boldsymbol{\omega}_{\text{pred}}| - |\boldsymbol{\omega}_{\text{gt}}| \big\|_2}{\big\| |\boldsymbol{\omega}_{\text{gt}}| \big\|_2},
\end{equation}
where $\boldsymbol{\omega} = \nabla \times u$ via second-order central finite differences.

\paragraph{Statistical Consistency.}
The probability density function (PDF) of a field quantity $q$ is estimated from a histogram. Let $\mathcal{Q}_{\text{pred}}$ and $\mathcal{Q}_{\text{gt}}$ collect predicted and observed samples over the spatial grid and evaluation time steps. We define the common range
\begin{equation}
[q_{\min},\, q_{\max}] = \big[\min(\mathcal{Q}_{\text{pred}} \cup \mathcal{Q}_{\text{gt}}),\; \max(\mathcal{Q}_{\text{pred}} \cup \mathcal{Q}_{\text{gt}})\big],
\end{equation}
and partition this interval into $B = 200$ equally spaced bins of width $\Delta q = (q_{\max} - q_{\min}) / B$. The histogram density is
\begin{equation}
p(q) = \frac{\text{count}_j}{N \cdot \Delta q},
\qquad q \in \text{bin}_j,\quad j=1,\ldots,B.
\end{equation}
For each pool, $\text{count}_j$ is the number of values in bin $j$, and $N$ is the total number of values. Normalization by $\Delta q$ gives a density that integrates to one. For generative methods, we pool ten realizations per test case. For deterministic methods, we use their single prediction. The resulting PDFs describe pooled marginal distributions of the reported field quantities.

The Jensen--Shannon distance is the square root of the divergence between the predicted and ground-truth histograms.
\begin{equation}
\text{JSD}_q = \sqrt{ \frac{1}{2} D_{\text{KL}}(p_{\text{pred}} \| m) + \frac{1}{2} D_{\text{KL}}(p_{\text{gt}} \| m) },
\end{equation}
with $m = \frac{1}{2}(p_{\text{pred}} + p_{\text{gt}})$, where $D_{\text{KL}}$ denotes the Kullback-Leibler divergence computed over the same 200-bin histograms.
\subsection{C.6 Ablation Variant Implementation}

The ablation variants share the Karras U-Net backbone and are evaluated on Cylinder and Combustion. With this backbone fixed, replacing LES filtering or removing physics-informed losses increases spectrum error on both benchmarks in the main-text ablation.

\paragraph{Gaussian Diffusion.}
This conventional diffusion reference uses standard DDPM Gaussian corruption~\cite{ho2020denoisingdiffusionprobabilisticmodels} with a linear variance schedule and 1,000 steps. It is trained to predict the noise with an $\ell_2$ denoising objective.

\paragraph{w/o Physics Informed Loss.}
Retains LES filtering forward process and $\mathcal{L}_{\text{spatial}}$, sets $w_{\text{freq}} = w_{\text{grad}} = w_{\text{lap}} = 0$. All other settings identical to the full model. Isolates the contribution of physics-informed regularization.

\paragraph{w/o LES Filtering.}
This variant uses standard DDPM Gaussian corruption with the same physics-informed loss weights as the full model. Comparing it with the full model tests the effect of the forward formulation with these loss terms present.
\begin{algorithm}[ht]
\caption{Progressive Temporal Conditioning (training-free)}
\label{alg:progressive_v2}
\begin{algorithmic}[1]
\REQUIRE Network $f_\theta$, ground-truth first frame $\bar{u}_{\text{GT}}^{(0)}$, number of filtering levels $K$, number of frames $T$, guidance scale $g_s$, number of guided frames $N_g$, base blend strength $\alpha_{\text{base}}$, decay factor $d$, noise scale $\sigma_{\text{sample}}$
\ENSURE Reconstructed field $\bar{u}^{(0)}$
\STATE $\bar{u} \gets G_{t_K} * \bar{u}_{\text{GT}}^{(0)} + \sigma_{\text{sample}}\boldsymbol{\epsilon}$ \hfill // or sample from prior $p(\bar{u}^{(K)})$
\FOR{$k = K$ \TO $1$}
    \STATE $k_0 \gets \max(0, \lfloor k \cdot (1 - g_s) \rfloor)$
    \STATE $\tilde{u}_0 \gets G_{t_{k_0}} * \bar{u}_{\text{GT}}^{(0)}$ \hfill // degrade GT first frame to leading level
    \STATE $\bar{u}[:,:,0,:,:] \gets \tilde{u}_0$ \hfill // hard-assign frame 0
    \FOR{$i = 1$ \TO $\min(N_g, T) - 1$}
        \STATE $\alpha \gets \alpha_{\text{base}} \cdot d^{\,i-1}$
        \STATE $\bar{u}[:,:,i,:,:] \gets \alpha \cdot \tilde{u}_0 + (1 - \alpha) \cdot \bar{u}[:,:,i,:,:]$
    \ENDFOR
    \STATE $\bar{u} \gets \bar{u} + f_\theta(\bar{u}, k)$ \hfill // reverse step (residual prediction)
    \IF{$\sigma_{\text{sample}} > 0 \land k > 1$}
        \STATE $\boldsymbol{\epsilon} \sim \mathcal{N}(\mathbf{0}, \sigma_{\text{sample}}^2\mathbf{I})$; $\boldsymbol{\epsilon}[:,:,0,:,:] \gets 0$
        \STATE $\bar{u} \gets \bar{u} + \boldsymbol{\epsilon}$
    \ENDIF
\ENDFOR
\RETURN $\bar{u}$
\end{algorithmic}
\end{algorithm}
\subsection{C.7 Training-Free Progressive Temporal Conditioning}

Progressive temporal conditioning guides the refinement of a coarse clip sampled using the prior in Appendix~A.5. The temporal modules are trained on clips whose frames share a filtering level. Injecting a fully resolved first frame early in the reverse process can create a scale mismatch with the remaining frames.

We use a training-free, two-level procedure that introduces a filtered version of the observed first frame during each reverse update.

\begin{itemize}
    \item \textbf{Level 1---Progressive Degradation Substitution.} The observed frame is filtered to a \emph{leading} level $k_0 = \max(0, \lfloor k \cdot (1 - g_s) \rfloor)$, where $g_s \in [0,1]$ is the guidance scale. At $g_s = 0$, frame~0 shares the current filter scale. At $g_s = 0.5$, it leads by half the steps. At $g_s = 1$, the procedure substitutes the fully resolved observation. We set $\bar{u}[:,:,0,:,:] \leftarrow \tilde{u}_0$, where $\tilde{u}_0 = G_{t_{k_0}} * \bar{u}_{\text{GT}}^{(0)}$. The temporal modules can use the leading detail in the filtered guide to inform nearby frames.

    \item \textbf{Level 2---Multi-Frame Exponential Blend.} The filtered GT is further soft-blended into nearby frames with exponentially decaying weights:
    \begin{equation}
    \alpha_i = \alpha_{\text{base}} \cdot d^{\,i-1}, \quad i = 1, \dots, N_g - 1,
    \end{equation}
    \begin{equation}
    \bar{u}[:,:,i,:,:] \leftarrow \alpha_i \cdot \tilde{u}_0 + (1 - \alpha_i) \cdot \bar{u}[:,:,i,:,:],
    \end{equation}
    where $\alpha_{\text{base}} \in [0.1, 0.5]$ controls base strength, $d \in (0, 1)$ controls per-frame decay, and $N_g$ is the number of directly guided frames. This provides spatially coherent guidance that naturally decays with temporal distance.
\end{itemize}

After conditioning, the standard reverse step proceeds ($\bar{u}^{(k-1)} = \bar{u}^{(k)} + f_\theta(\bar{u}^{(k)}, k)$), followed by noise injection \emph{skipping frame 0} to preserve the injected GT signal.

\paragraph{Design Choices.} (i)~\textbf{Frame 0 noise protection:} noise is zeroed on frame~0 (line~12), preventing the injected GT signal from being corrupted. (ii)~\textbf{Guidance scale $g_s$:} $0.5$ (default) provides a balanced lead; $g_s > 0.5$ approaches hard-substitution and risks mismatch artifacts. (iii)~\textbf{Exponential decay:} $d = 0.4$ (default) yields weights $[0.3, 0.12, 0.048, 0.019]$ for $N_g = 5$, confining strong guidance to temporally adjacent frames where content similarity is highest. (iv)~\textbf{Training-free:} the entire procedure requires no fine-tuning---it operates purely at inference time by manipulating intermediate states before each reverse step.


\section{Appendix D}

This appendix provides supplementary qualitative and statistical analyses across all benchmarks.

\subsection{D.1 Qualitative Comparisons}

\begin{figure*}[tp]
    \centering
    \begin{subfigure}{\textwidth}
        \centering
        \includegraphics[width=\textwidth]{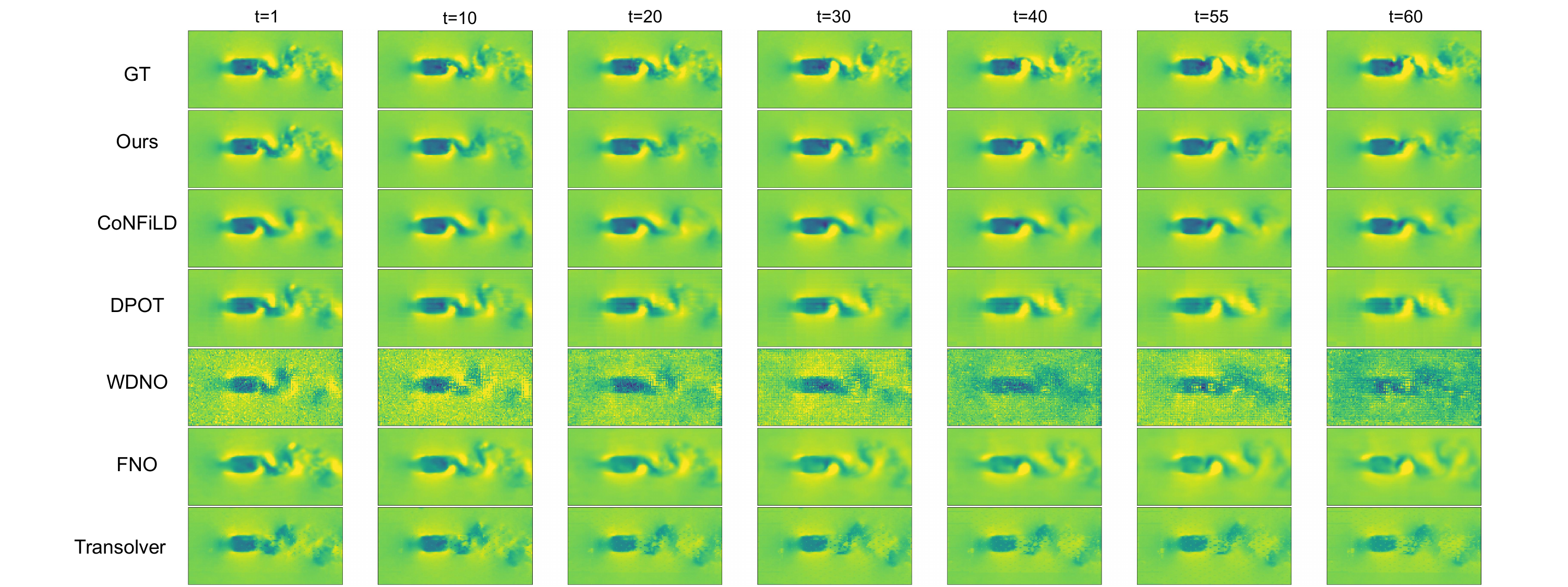}
        \caption{Cylinder.}
        \label{fig:qualitative_cylinder}
    \end{subfigure}
    \\[8pt]
    \begin{subfigure}{\textwidth}
        \centering
        \includegraphics[width=\textwidth]{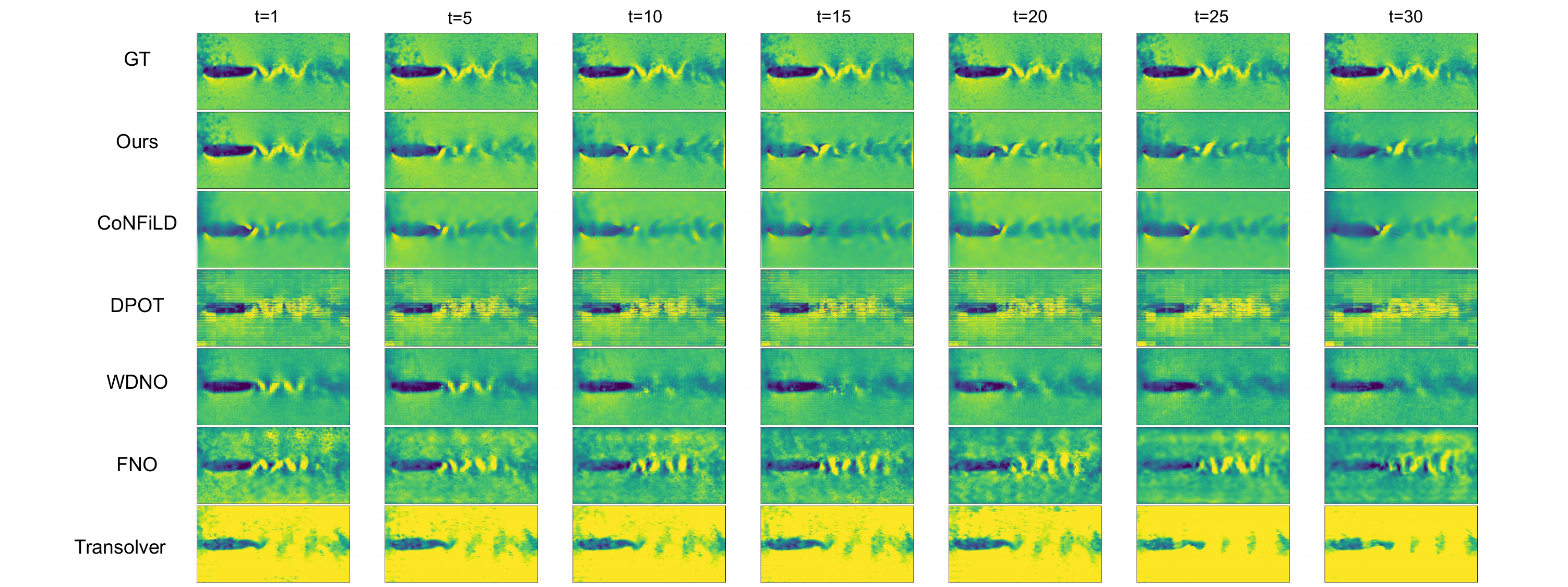}
        \caption{Foil.}
        \label{fig:qualitative_foil}
    \end{subfigure}
    \caption{Extended qualitative comparisons on Cylinder and Foil benchmarks.}
    \label{fig:qualitative_cylinder_foil}
\end{figure*}

\begin{figure*}[tp]
    \centering
    \begin{subfigure}{\textwidth}
        \centering
        \includegraphics[width=\textwidth]{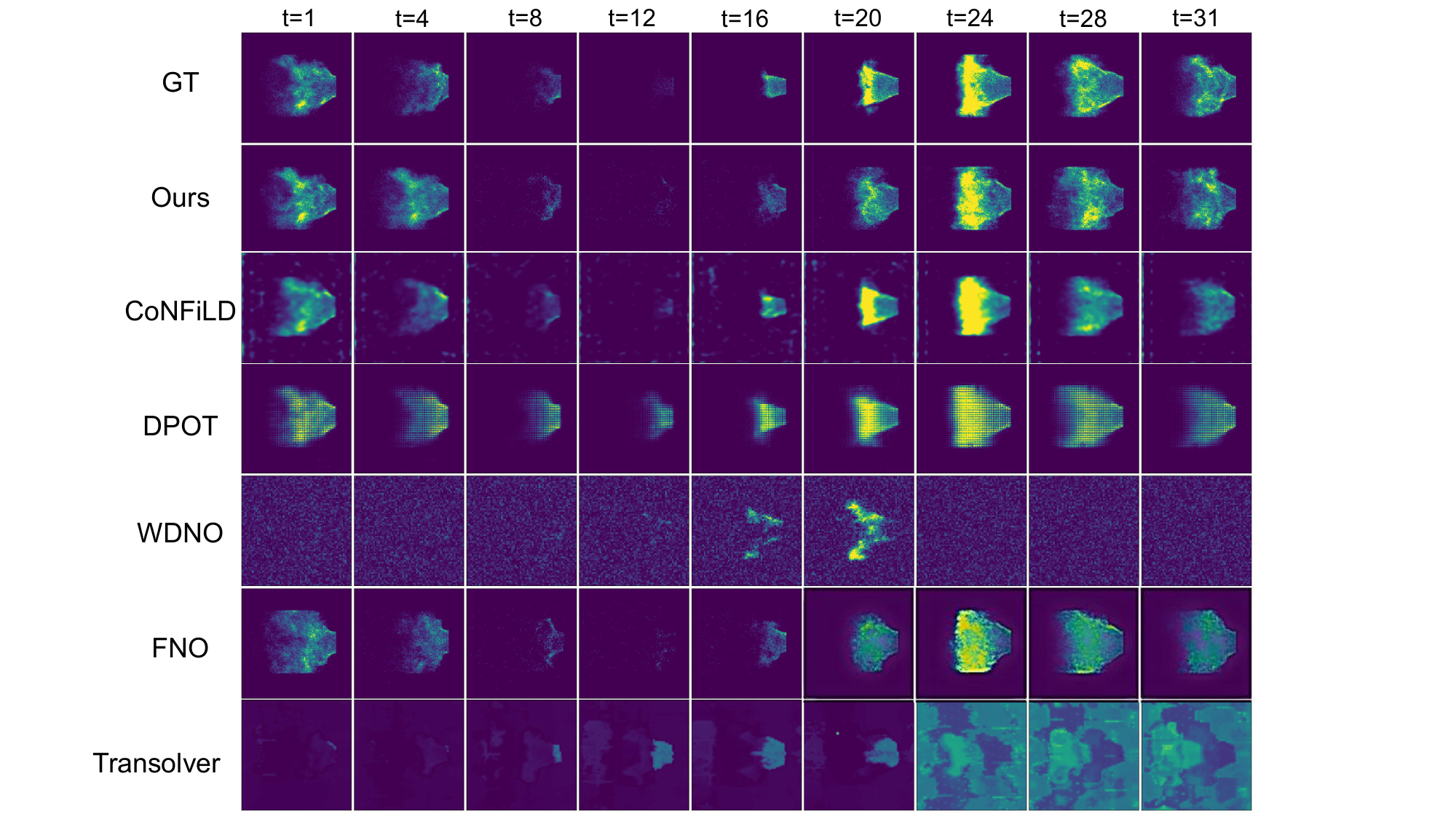}
        \caption{Combustion.}
        \label{fig:qualitative_combustion}
    \end{subfigure}
    \\[8pt]
    \begin{subfigure}{\textwidth}
        \centering
        \includegraphics[width=\textwidth]{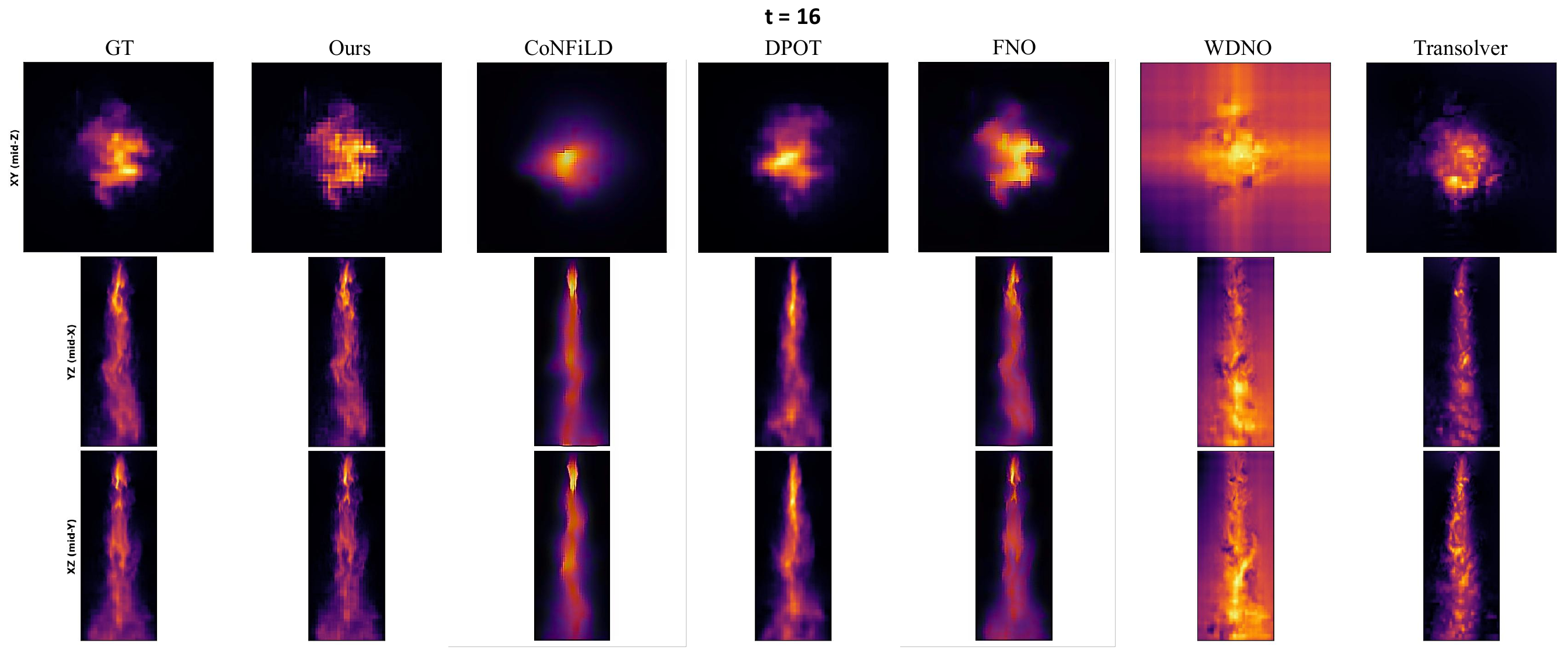}
        \caption{PoolFire.}
        \label{fig:qualitative_poolfire}
    \end{subfigure}
    \caption{Extended qualitative comparisons on Combustion and PoolFire benchmarks.}
    \label{fig:qualitative_combustion_poolfire}
\end{figure*}

\begin{figure*}[tp]
    \centering
    \includegraphics[width=0.95\textwidth]{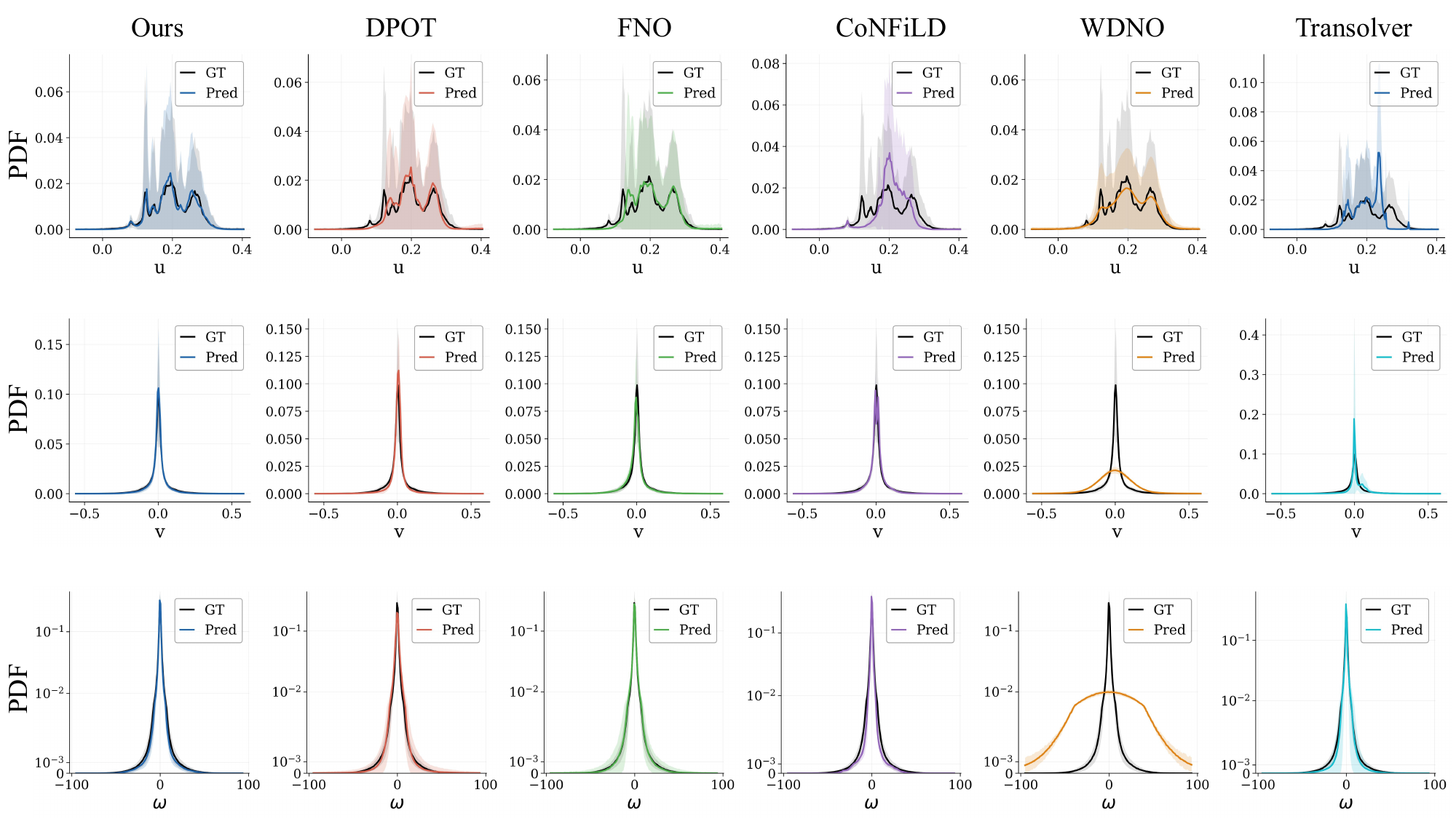}
    \caption{Extended PDF comparisons for all velocity components on Cylinder.}
    \label{fig:pdf_supp}
\end{figure*}

\begin{figure*}[tp]
    \centering
    \begin{subfigure}{\textwidth}
        \centering
        \includegraphics[width=0.95\textwidth]{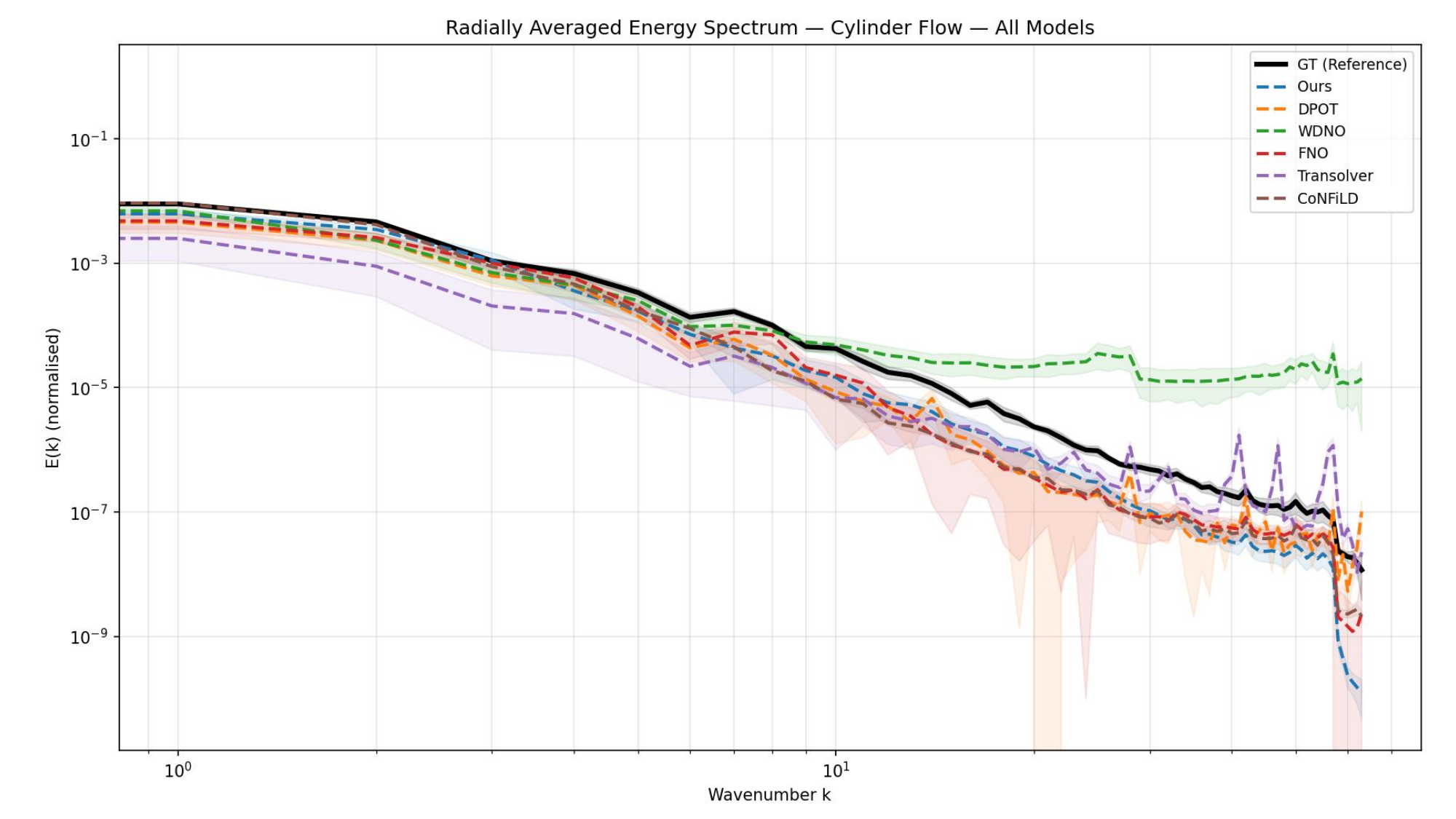}
        \caption{Kinetic energy spectra comparison on Cylinder.}
        \label{fig:spectrum_supp}
    \end{subfigure}
    \\[8pt]
    \begin{subfigure}{\textwidth}
        \centering
        \includegraphics[width=0.95\textwidth]{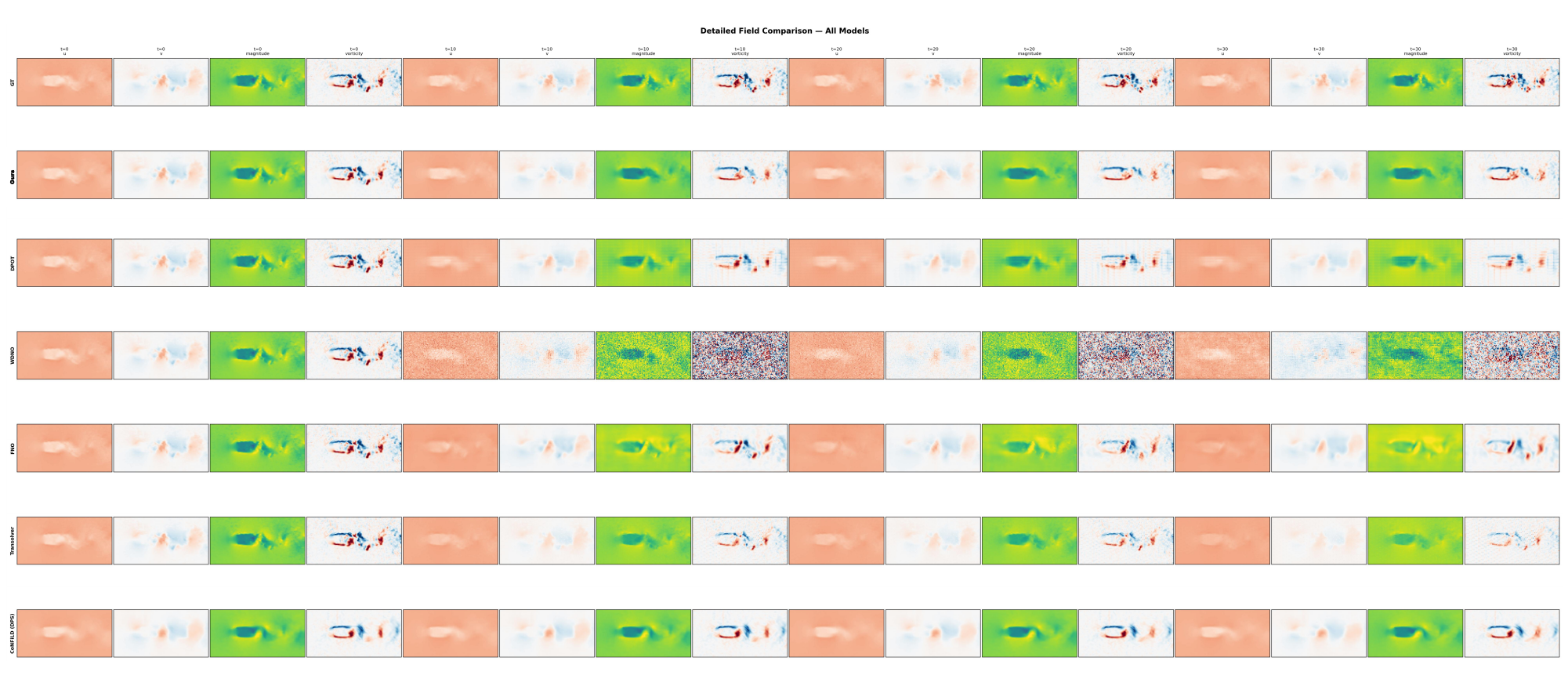}
        \caption{Detailed comparison on Cylinder.}
        \label{fig:details_cylinder}
    \end{subfigure}
    \caption{Supplementary analyses on Cylinder: kinetic energy spectra and detailed velocity/vorticity comparisons.}
    \label{fig:supp_analyses}
\end{figure*}

Figures~\ref{fig:qualitative_cylinder_foil} and~\ref{fig:qualitative_combustion_poolfire} present extended qualitative comparisons across all benchmarks, visualizing representative snapshots and absolute error maps for all methods.
Figures~\ref{fig:pdf_supp}, \ref{fig:spectrum_supp}, and~\ref{fig:details_cylinder} provide supplementary analyses for Cylinder: PDF distributions (Figure~\ref{fig:pdf_supp}), kinetic energy spectra, and detailed velocity/vorticity comparisons (Figure~\ref{fig:supp_analyses}).

\subsection{D.2 Statistical Consistency}
Figure~\ref{fig:pdf_supp} extends the main-text PDF comparison on Cylinder. Tables~\ref{tab:jsd_foil}, \ref{tab:jsd_combustion}, and \ref{tab:jsd_poolfire} report Jensen--Shannon distances for Foil, Combustion, and PoolFire, using the definition in Appendix~C.5.

\begin{table*}[tp]
\centering
\begin{minipage}{0.45\textwidth}
\centering
\begin{tabular}{lccc}
\toprule
\textbf{Method} & \textbf{JSD}$_u$ $\downarrow$ & \textbf{JSD}$_v$ $\downarrow$ & \textbf{JSD}$_{\text{vort}}$ $\downarrow$ \\
\midrule
FNO          & 0.4121 & 0.0916 & \textbf{0.0653} \\
Transolver   & 0.4731 & 0.2946 & 0.1823 \\
DPOT         & 0.7614 & 0.1447 & 0.8001 \\
WDNO         & 0.3246 & 0.3121 & 0.4833 \\
CoNFiLD      & 0.2056 & 0.1643 & 0.1958 \\
\textbf{ProSGS} & \textbf{0.1500} & \textbf{0.0824} & 0.1695 \\
\bottomrule
\end{tabular}
\caption{JSD comparison on Foil. Lower values indicate better statistical consistency.}
\label{tab:jsd_foil}
\end{minipage}
\hfill
\begin{minipage}{0.45\textwidth}
\centering
\begin{tabular}{lc}
\toprule
\textbf{Method} & \textbf{JSD}$_{\text{field}}$ $\downarrow$ \\
\midrule
FNO          & 0.7090 \\
Transolver   & 0.9188 \\
DPOT         & 0.7222 \\
WDNO         & 0.8254 \\
CoNFiLD      & 0.2031 \\
\textbf{ProSGS} & \textbf{0.0741} \\
\bottomrule
\end{tabular}
\caption{JSD comparison on Combustion (OH intensity scalar field). Lower values indicate better statistical consistency.}
\label{tab:jsd_combustion}
\end{minipage}
\end{table*}

\begin{table*}[tp]
\centering
\begin{tabular}{lcccc}
\toprule
\textbf{Method} & \textbf{JSD}$_u$ $\downarrow$ & \textbf{JSD}$_v$ $\downarrow$ & \textbf{JSD}$_w$ $\downarrow$ & \textbf{JSD}$_{\text{vort}}$ $\downarrow$ \\
\midrule
FNO          & 0.8372 & 0.8791 & 0.9703 & 0.5620 \\
Transolver   & 0.4152 & 0.3918 & 0.2330 & 0.4056 \\
DPOT         & 0.2735 & 0.2962 & 0.1524 & 0.1719 \\
WDNO         & 0.3518 & 0.3089 & 0.5020 & 0.3782 \\
CoNFiLD      & 0.2367 & 0.2541 & 0.2845 & 0.2721 \\
\textbf{ProSGS} & \textbf{0.0314} & \textbf{0.0353} & \textbf{0.0547} & \textbf{0.0622} \\
\bottomrule
\end{tabular}
\caption{JSD comparison on PoolFire. Lower values indicate better statistical consistency.}
\label{tab:jsd_poolfire}
\end{table*}

\paragraph{Summary of Supplementary Results.}
Across the main and supplementary tables, ProSGS attains the lowest Jensen--Shannon distance on 10 of 11 reported quantities. FNO achieves the lowest distance for vorticity magnitude on Foil. The main-text results also show metric-specific trade-offs. CoNFiLD attains the lowest spectrum error on Foil, and DPOT leads on PoolFire. The comparisons show close agreement with observed flow statistics across several regimes, alongside strong fine-scale reconstruction on Cylinder and Combustion.

\bibliography{aaai2027}

\endgroup

\end{document}